\documentclass[10pt,twocolumn,letterpaper]{article}

\usepackage[pagenumbers]{cvpr} 

\usepackage{cuted} 

\usepackage{currfile} 

\usepackage{caption} 

\definecolor{OurDarkColor}{rgb}{0.10, 0.55, 0.10}
\definecolor{OurColor}{rgb}{0.9137, 0.9647, 0.9804}
\definecolor{blond}{RGB}{250, 240, 190} 

\newcommand{\tit}[1]{\smallbreak\noindent\textbf{#1.}}
\newcommand{\tinytit}[1]{\noindent\textbf{#1.}}

\newcommand{\titnodot}[1]{\smallbreak\noindent\textbf{#1}}

\newcommand{\mllm}{\mathcal{M}}
\newcommand{\visenc}{\mathcal{V}}
\newcommand{\proj}{\mathrm{proj}}
\newcommand{\mask}{\langle \mathrm{MASK} \rangle}

\newcommand{\ours}{Denoising Residuals\xspace}

\newcommand{\inc}[1]{\textcolor{OurDarkColor}{\textbf{\footnotesize$\Delta$+#1}}}
\newcommand{\dec}[1]{\textcolor{red}{\textbf{\footnotesize$\Delta$-#1}}}

\newcommand{\deczero}{\textcolor{darkgray!90}{\textbf{\footnotesize$\Delta$-0.0}}}

\usepackage{graphicx}
\usepackage{booktabs}
\usepackage{multirow}
\usepackage{makecell}
\usepackage{lipsum}
\usepackage[table]{xcolor}

\usepackage{algorithm}
\usepackage[noend]{algpseudocode}

\makeatletter
\patchcmd{\@maketitle}{\vspace*{24pt}}{\vspace*{15pt}}{}{%
  \PackageWarningNoLine{title-spacing}{Could not adjust CVPR title spacing}%
}
\makeatother

\definecolor{cvprblue}{rgb}{0.21,0.49,0.74}
\usepackage[pagebackref,breaklinks,colorlinks,allcolors=cvprblue]{hyperref}

\def\confName{CVPR}
\def\confYear{2027}

\title{\textit{Remember, but Drop the Clocks}: Training-Free Denoising Residuals for\\Multimodal Diffusion Language Models}

\author{
  Federico Melis\textsuperscript{$\dag$1} \quad
  Thomas Bertolani\textsuperscript{$\dag$1,2} \quad
  Leonardo Zini\textsuperscript{1} \quad
  Alberto Compagnoni\textsuperscript{1,2} \\
  Sara Sarto\textsuperscript{1} \quad
  Marcella Cornia\textsuperscript{1} \quad
  Lorenzo Baraldi\textsuperscript{1} \\[1ex]
  \textsuperscript{1}University of Modena and Reggio Emilia \quad
  \textsuperscript{2}University of Pisa \\[1ex]
  \small\href{https://aimagelab.github.io/DenoisingResiduals}{\texttt{aimagelab.github.io/DenoisingResiduals}}
  \vspace{-0.2cm}
}

\begin{document}
\maketitle
\begingroup
  \renewcommand{\thefootnote}{\ensuremath{\dagger}}
  \footnotetext[0]{Equal contribution.}
\endgroup
\begin{abstract}
Diffusion language models are emerging as a compelling alternative to autoregressive models, and their multimodal variants now address visual understanding and image generation. At inference time, however, each denoising step works in isolation, discarding the continuous representations it has just computed. Existing remedies either learn a channel across steps on text-only models, or intervene within the current step without reusing past computation. In this work, we propose \textbf{\ours}, a training-free mechanism built on a simple principle: keep what the model has computed, drop when it was computed. \ours carries each attention output to the next denoising step after subtracting the denoising progress it encodes. We show that this temporal signal differs between masked and decoded tokens, and estimate it with one clock per token state, leaving weights and architecture untouched. On five multimodal diffusion models, \ours improves mathematical and scientific reasoning by up to 7.2 points on average and instruction following for every model, consistently improves reasoning when decoding multiple tokens per step, and can also be applied to image generation. Source code will be made publicly available.
\end{abstract}

\vspace{-.3cm}
\section{Introduction}
\vspace{-0.1cm}
\label{sec:intro}
In recent years, autoregressive large language models have set the standard for text generation, and their multimodal extensions have brought the same next-token paradigm to visual understanding and image generation~\cite{wu2025janus,cui2025emu3.5,deng2025bagel,liu2023llava,bai2025qwen3vl,caffagni2024revolution}. In parallel, diffusion language models have emerged as a credible alternative to left-to-right decoding~\cite{nie2025large,ye2025dream,cheng2026sdar,wu2026fastdllmv2,wu2026dreamreasoner,yu2026idlm, bertolani2026dlmanalysis}: rather than committing to one token at a time, they refine a fully masked response over a sequence of denoising steps, enabling parallel generation and bidirectional context. The vision community has quickly embraced this paradigm, with multimodal diffusion models for visual understanding~\cite{li2025lavida,you2026lladav,yu2026dimple,ye2025dreamvl,wu2026fastdvlm} and unified models that both understand and generate images~\cite{yang2025mmada,li2026lavidao,ai2026llada2.0uni,xin2025lumina,li2026sparselavida,shi2026muddit}.

\begin{figure}[t]
    \centering
    \includegraphics[width=0.99\columnwidth]{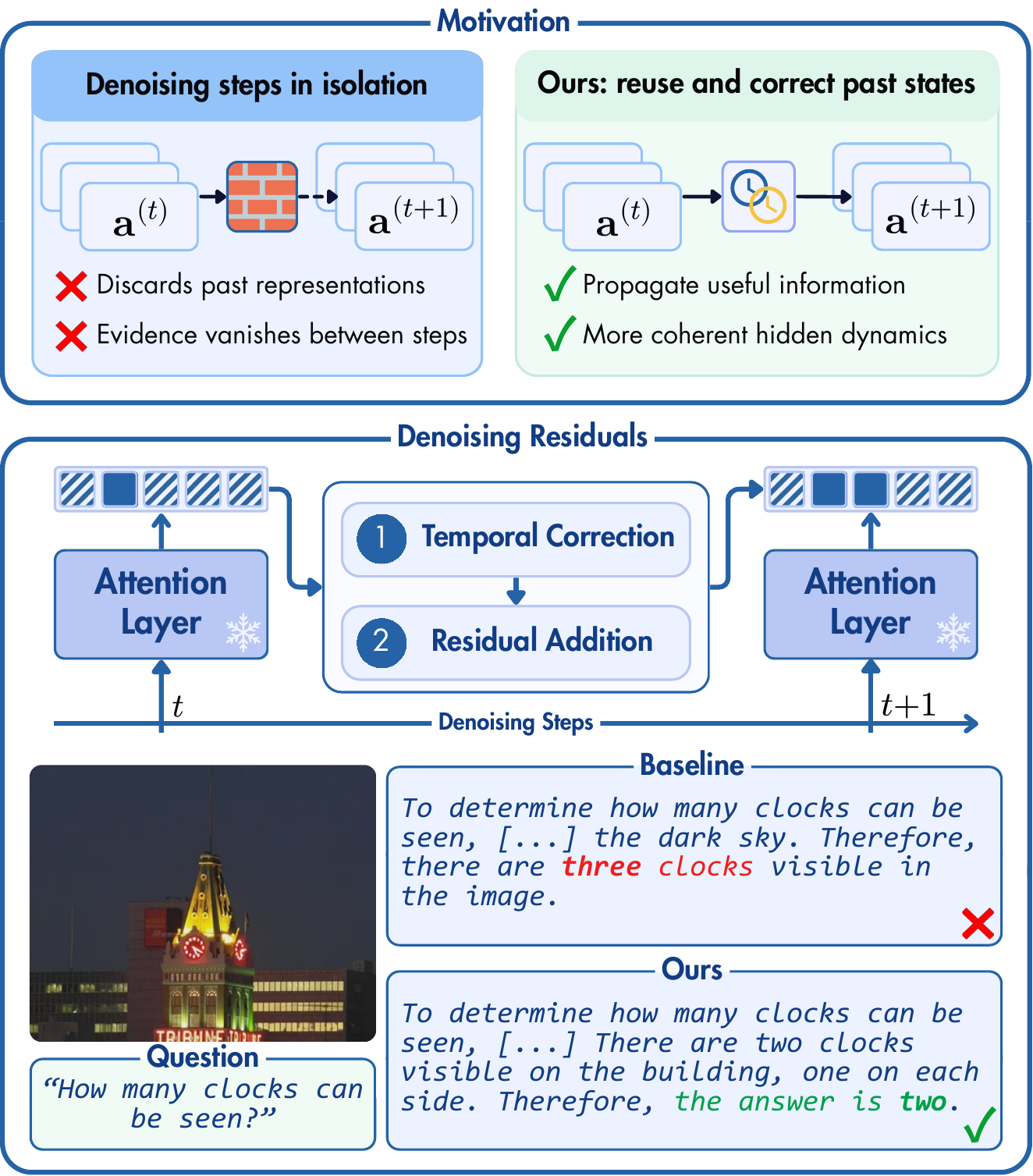}
    \vspace{-0.2cm}
    \caption{\textbf{Overview of \ours.} Standard diffusion inference discards, at every step, the representations it has just computed (\textit{top left}). \ours keeps what the model has computed and drops when it was computed (\textit{top right}): the attention output of the previous step is corrected by subtracting the clock of its token state, and then added to the current one (\textit{middle}).}
  \label{fig:teaser}
  \vspace{-0.5cm}
\end{figure}

Yet, at inference time, each denoising step works in isolation. A step builds rich continuous representations of image and response, commits a handful of tokens, and throws everything else away: the next step restarts from the discrete sequence alone. This \textit{sampling wall}~\cite{jo2026loopholing} (Fig.~\ref{fig:teaser}, top) -- a model that keeps forgetting what it has just computed -- is particularly costly in multimodal models, where evidence gathered from the image at one step, such as an object recognized but not committed, can vanish at the next step.

Existing approaches have tackled the limitations of diffusion inference along three lines. A first line of work bridges consecutive steps with a continuous pathway, but learns it, either by retraining the diffusion model or by attaching trainable modules to it~\cite{jo2026loopholing,hu2026residualcontext,xia2026metastate}. Developed for text-only diffusion language models, they would require a costly training stage for every multimodal backbone. A second line keeps the model frozen and intervenes at inference time~\cite{hong2026mpdpac,kim2026pspvrg,kim2026stveto}, suppressing representation drift, discouraging premature answers or vetoing unstable token commitments. These methods, however, act on the current step, using at most scalar statistics of past steps such as token confidences, and still discard the representations computed along the way. Finally, caching methods reuse the hidden states of earlier steps without training~\cite{ma2024deepcache,ma2025dkvcache,liu2026dllmcache}, but to accelerate inference rather than to improve it.

In this paper, we show that remembering pays off. Following the objects that LaViDa~\cite{li2025lavida} names while describing an image (Fig.~\ref{fig:loss_rate}), we find that the model routinely forgets what it has already found: between 14\% and 26\% of the objects proposed at still-masked positions vanish at the following step, and over 11\% of the objects it mentions never reach the final answer. The model does not fail to see these objects, it throws them away: a training-free \textit{full residual}, which carries each attention output to the next step, lowers the loss at every stage and raises final recall.

Reusing activations, however, has a side effect. Diffusion language models silently encode how far denoising has progressed in their hidden states, through so-called \textit{subliminal clocks}~\cite{rulli2026subliminalclocks}: a reused activation brings along its original clock, which may be out of sync with the current one or amplify it. We find that, in multimodal diffusion models, these clocks are not one but two. Masked and decoded tokens follow distinct temporal trajectories, to the point that a single clock fitted on all positions predicts the progress of decoded tokens worse than a constant guess, whereas two clocks, one per token state, are accurate on both.

Hence our principle: keep what the model has computed, drop when it was computed. Following it, we propose \textbf{\ours}, which first corrects the attention output of the previous denoising step by subtracting the clock that matches its token state and progress, and then adds it to the current one (Fig.~\ref{fig:teaser}, middle). To the best of our knowledge, \ours is the first method that reuses hidden representations across denoising steps to improve the inference of a frozen diffusion model, and it applies without any training to both visual understanding and image generation.

Experimentally, on five multimodal diffusion models for understanding and five unified models for generation, \ours improves visual reasoning and instruction following, with gains of up to 7.2 points in average reasoning accuracy. It further improves parallel decoding, reduces omitted reasoning traces, and the same method transfers to image generation.

\noindent To sum up, our main contributions are as follows:
\begin{itemize}
    \item We show that multimodal diffusion language models discard information they have already extracted, losing over 11\% of the objects found during denoising, and that a training-free full residual recovers part of it.
    \item We show that the denoising progress differs between masked and decoded tokens, so a single clock misrepresents the latter, and introduce state clocks to track it.
    \item We introduce \ours, which reuses attention outputs across steps after removing their state-conditioned temporal component, and validate it on multimodal understanding and generation, including reasoning, instruction following, and parallel decoding.
\end{itemize}

\section{Related Work}
\vspace{-0.1cm}
\label{sec:related_work}

\tinytit{Multimodal Diffusion Models}
Building on discrete diffusion~\cite{austin2021structured,lou2024discrete,sahoo2024simple,shi2024simplified}, diffusion language models (DLMs)~\cite{nie2025large,ye2025dream,cheng2026sdar,yu2026idlm} have emerged as an alternative to autoregressive generation, producing sequences through iterative denoising rather than left-to-right decoding. Multimodal DLMs such as LaViDa~\cite{li2025lavida}, LLaDA-V~\cite{you2026lladav}, and others~\cite{wu2026fastdvlm,ye2025dreamvl,zeng2025diffusionvl} extend this paradigm to visual question answering, reasoning, and instruction following, while unified architectures such as MMaDA~\cite{yang2025mmada}, LaViDa-O~\cite{li2026lavidao}, and related approaches~\cite{xin2025lumina,shi2026muddit,xie2025showo2,li2026sparselavida} support both understanding and visual generation within a shared framework. Despite their different objectives and token representations, these models share the iterative refinement on which our training-free mechanism operates.

\tit{Information Preservation Across Denoising Steps}
Discrete diffusion discards continuous information during categorical sampling, limiting its reuse across denoising steps. Several works restore a continuous channel across steps by training the model or additional components. Self-conditioning~\cite{chen2023analogbits} trains the model to take its previous prediction as an additional input, while Loopholing~\cite{jo2026loopholing} addresses this sampling wall with a deterministic latent pathway, trained through self-conditioning. Residual Context Diffusion~\cite{hu2026residualcontext} trains a module that converts the representations of discarded tokens into contextual residuals for the next step, and MetaState~\cite{xia2026metastate} equips a frozen backbone with trainable memory modules. Feature caching instead reuses intermediate states across steps to accelerate inference, both in image diffusion models~\cite{ma2024deepcache,ma2024learning,liu2025teacache} and in DLMs~\cite{ma2025dkvcache,liu2026dllmcache}, replacing part of the current computation with features from previous steps.
Differently from methods that learn a continuous channel, we propagate hidden states across steps without any training, and, differently from feature caching, we add the activations of the previous step to the current computation instead of replacing them, so as to improve accuracy rather than speed.

\tit{Representation Dynamics and Temporal Information}
Recent analyses of DLMs study how predictions evolve across denoising steps. Time Is a Feature~\cite{wang2026time} shows that correct intermediate predictions are often overwritten during later refinement, similar instabilities emerge under classifier guidance~\cite{kim2025tta}, and the answer is often identifiable well before the final step~\cite{li2026prophet}. In multimodal DLMs, MPD-PAC~\cite{hong2026mpdpac} relates the drift of hidden representations to repetitive generation and weak visual grounding, Thinking Diffusion~\cite{kim2026pspvrg} counters premature answers with a position and step penalty (PSP) and strengthens visual conditioning through visual reasoning guidance (VRG), and ST-Veto~\cite{kim2026stveto} vetoes token commitments that are temporally unstable or weakly grounded. At the level of representations, sparse autoencoders have been used to interpret DLMs~\cite{wang2026dlmscope}, and Subliminal Clocks~\cite{rulli2026subliminalclocks} shows that denoising progress can be probed from hidden states and steered in a low-dimensional subspace. Differently from the interventions above, which act within a single step, we reuse the representations computed at previous steps, and rather than steering the temporal signal, we study it in multimodal DLMs and remove it, per token state, from the carried activations.

\section{Proposed Method}
\begin{figure*}[t]
    \centering
    \includegraphics[width=0.99\linewidth]{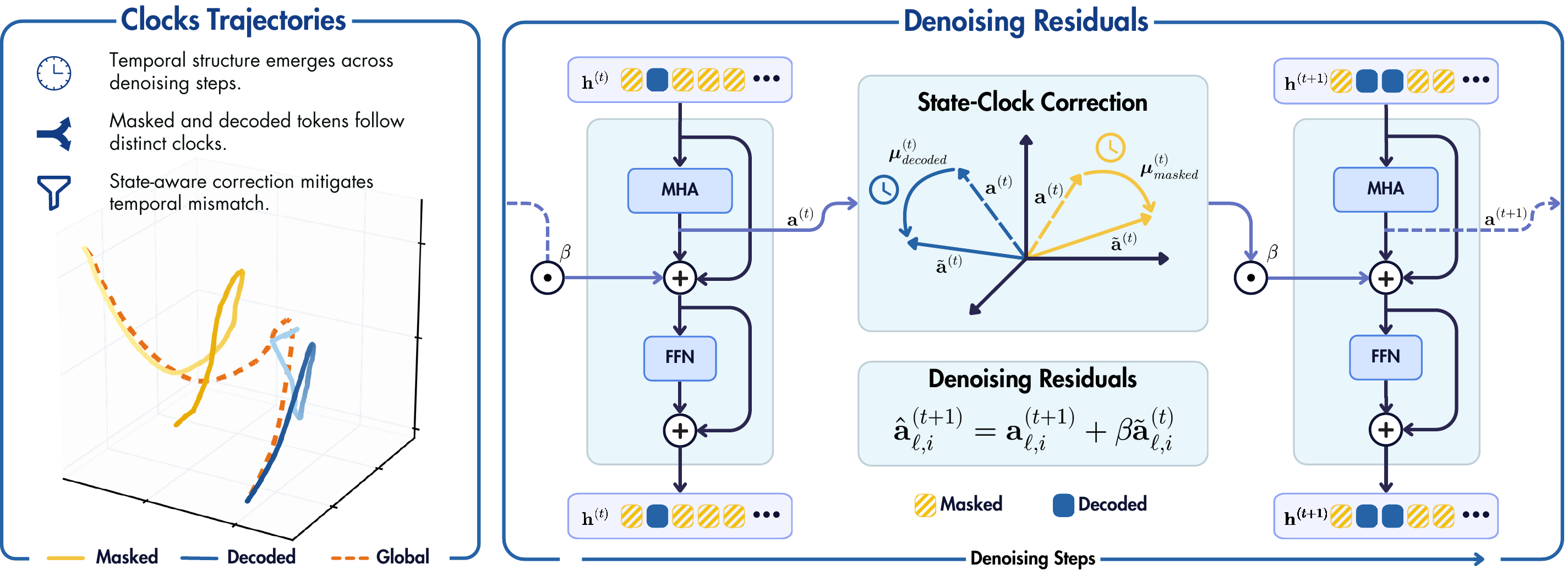}
    \vspace{-0.2cm}
    \caption{\textbf{\ours in detail.} \textit{Left}: masked and decoded tokens follow distinct temporal trajectories, which a single global clock cannot capture. \textit{Right}: the attention output computed at the previous denoising step is first corrected by subtracting the clock matching its token state (masked or decoded) and denoising progress, and then added to the current attention output, scaled by the residual strength $\beta$.}
  \label{fig:method}
  \vspace{-0.3cm}
\end{figure*}

\vspace{-0.1cm}
\label{sec:method}
\ours lets a multimodal diffusion language model reuse, at each denoising step, what it has computed at the previous one. Following the principle of keeping what the model has computed while dropping when it was computed, we build it in three stages, after introducing our notation (Sec.~\ref{sec:preliminaries}). We first measure what is lost between consecutive steps, and show that a full residual, which directly propagates attention outputs, already recovers part of it (Sec.~\ref{sec:reuse}). We then show that these activations also encode the denoising progress at which they were computed, and that this temporal signal, which we capture with \textit{state clocks}, differs between masked and decoded tokens (Sec.~\ref{sec:clocks}). Finally, we combine the two findings into \ours, which subtracts the matching state clock from each activation before reusing it (Sec.~\ref{sec:denoising_residuals}). An overview of our approach is illustrated in Fig.~\ref{fig:method}.

\subsection{Preliminaries}
\vspace{-0.1cm}
\label{sec:preliminaries}
\tinytit{Multimodal Diffusion Language Models}
We consider multimodal diffusion language models $\mllm$~\cite{li2025lavida,you2026lladav}, comprising a pre-trained masked diffusion language model~\cite{nie2025large,sahoo2024simple}, a vision encoder $\visenc$, and a projector $\proj$. Given an image $I$, text generation is conditioned on its visual embeddings $\mathbf{v}=\proj(\visenc(I))$ and a textual prompt $\mathbf{p}$, and produces a response $\mathbf{x}=(x_1,\dots,x_N)$. Generation starts from a fully masked sequence $\mathbf{x}^{(0)}=(\mask,\dots,\mask)$ and proceeds through $T$ denoising steps, each replacing a subset of masked positions with tokens.

\begin{figure}[t]
    \centering
    \includegraphics[width=0.99\linewidth]{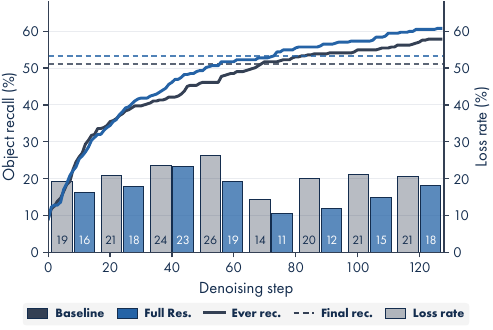}
    \vspace{-0.2cm}
    \caption{\textbf{Object mentions are lost during denoising; activation reuse recovers part of them.} Ever (solid) and final (dashed) recall on the \textit{left} axis; per-bin loss rate (bars) on the \textit{right} axis. LaViDa without (Baseline) and with (Full Res.) the full residual.}
  \label{fig:loss_rate}
  \vspace{-0.4cm}
\end{figure}

At each denoising step $t$, $\mllm$ predicts a distribution $p_\theta$ over the vocabulary for every position $i$ that is still masked, and proposes the most likely token as
\begin{equation}
    \hat{x}_i^{(t)} = \underset{x_i}{\arg\max}\ p_\theta\!\left(x_i \mid\mathbf{x}^{(t)},\mathbf{v},\mathbf{p}\right).
\end{equation}
An unmasking policy then selects which proposals to commit. The selected positions become \emph{decoded}, while the remaining ones stay \emph{masked}: their proposals are discarded and recomputed from scratch at the next step. After $T$ steps all positions are decoded, yielding the final response $\mathbf{x}^{(T)}$.

Internally, each denoising step is a full forward pass through the $L$ transformer layers of $\mllm$. Denoting with $\mathbf{h}_{\ell}^{(t)}$ the input of the $\ell$-th layer $f_\ell$ at step $t$, its output is
\vspace{-0.05cm}
\begin{equation}
    \mathbf{h}_{\ell+1}^{(t)} = f_\ell\!\left(\mathbf{h}_{\ell}^{(t)}\right).
    \vspace{-0.05cm}
\end{equation}
Hidden representations are propagated across layers, but not across denoising steps: no connection carries $\mathbf{h}_{\ell}^{(t)}$ to step $t+1$, and consecutive steps communicate only through $\mathbf{x}^{(t)}$.

\tit{Unified Diffusion Models}
Unified diffusion models~\cite{yang2025mmada,li2026lavidao} also generate images, represented as sequences of $M$ visual codes $\mathbf{z}=(z_1,\dots,z_M)$. Conditioned on a prompt $\mathbf{p}$, the fully masked sequence $\mathbf{z}^{(0)}$ is unmasked over $T$ steps, and an image decoder maps $\mathbf{z}^{(T)}$ to an image.

\subsection{Reusing Activations Across Denoising Steps}
\label{sec:reuse}

\tinytit{What Is Lost Between Steps}
To quantify what is lost between steps, we track the objects mentioned in image descriptions. We use LaViDa~\cite{li2025lavida} to describe $100$ test images from GranD~\cite{rasheed2024grand}, whose object annotations serve as reference, over $128$ denoising steps. At each step $t$, we build a complete \emph{intermediate description} by keeping the decoded tokens and filling every masked position $i$ with its current proposal $\hat{x}_i^{(t)}$, revealing also uncommitted objects.

We compute three metrics, averaged over images. The \emph{final recall} is the fraction of reference objects mentioned in the generated description, and the \emph{ever recall} at step $t$ the fraction mentioned in at least one intermediate description up to $t$: at the last step, their gap counts the objects that the model proposed and lost. The \emph{loss rate} is the fraction of object mentions proposed at still-masked positions at step $t$ that no longer appear in the same span at step $t+1$.

As shown in Fig.~\ref{fig:loss_rate}, intermediate predictions are far from stable. Without any intervention, between 14\% and 26\% of the object mentions proposed at masked positions are lost at the following step, depending on the bin of 16 steps. As a result, ever recall reaches 57.9\% while final recall stops at 51.2\%: more than one in nine of the objects that the model mentions during denoising never reaches the completed description. These objects are not missed but lost. Further details are provided in the supplementary material.

\tit{Full Residual}
If these objects are discarded rather than never extracted, the activations computed at a step should still hold the evidence behind them, and carrying these activations forward should bring part of the objects back. To test this hypothesis, we introduce the full residual, a training-free intervention that directly propagates attention outputs across consecutive steps. Let $\mathbf{a}_{\ell,i}^{(t)}$ denote the attention output at layer $\ell$, token position $i$, and denoising step $t$, before its addition to the residual stream. We modify this output as
\begin{equation}
    \hat{\mathbf{a}}_{\ell,i}^{(t)}
    =
    \mathbf{a}_{\ell,i}^{(t)}
    + \beta \mathbf{a}_{\ell,i}^{(t-1)},
    \label{eq:full_residual}
\end{equation}
where $\beta$ controls the strength of the propagated activation. The first denoising step is left unchanged. Note that the term carried from step $t-1$ is the raw attention output $\mathbf{a}_{\ell,i}^{(t-1)}$ and not its modified version $\hat{\mathbf{a}}_{\ell,i}^{(t-1)}$, so that residuals do not accumulate recursively across steps.

With $\beta=0.3$, the full residual lowers the loss rate in every bin (Fig.~\ref{fig:loss_rate}) and increases ever recall from 57.9\% to 60.8\% and final recall from 51.2\% to 53.3\%. The hypothesis is confirmed: the activations that standard inference discards still hold information that later steps can exploit.

\subsection{Estimating State Clocks}
\vspace{-0.1cm}
\label{sec:clocks}

\tinytit{Temporal Mismatch}
The full residual carries the previous activation as a whole. Previous work has shown that text-only diffusion language models encode denoising progress in their activations through subliminal clocks~\cite{rulli2026subliminalclocks}. If the same holds in the multimodal setting, adding the previous activation also introduces its temporal component, reinforcing redundant information when both activations belong to the same denoising stage and potentially introducing a mismatch when they do not. We therefore estimate and remove this temporal component before reuse, investigating whether a single clock fits all positions or masked and decoded tokens follow different trajectories (Fig.~\ref{fig:method}, left).

\tit{Global Clock}
We define the denoising progress $\tau^{(t)}\in[0,1]$ as the fraction of response positions that are decoded at the input of step $t$, and discretize it into $B$ bins through a function $b(\cdot)$. A \emph{global clock} is a set of reference vectors, one per layer and progress bin, shared across token states and obtained by averaging the attention outputs observed on a calibration set, as
\vspace{-0.2cm}
\begin{equation}
    \boldsymbol{\mu}(b,\ell) = \frac{1}{|\mathcal{C}_b|}\sum_{(i,t)\in\mathcal{C}_b}\mathbf{a}_{\ell,i}^{(t)},
    \label{eq:global_clock}
    \vspace{-0.05cm}
\end{equation}
where $\mathcal{C}_b$ collects the response positions $i$ and steps $t$ of the calibration generations for which $b(\tau^{(t)})=b$. To verify how well these vectors capture temporal information, we use them to predict the denoising progress on a separate validation set: given an attention output, we retrieve the nearest clock vector of the same layer and take the midpoint of its bin as the predicted progress. We report the mean absolute error (MAE) against a constant predictor of 50\% progress.

\begin{figure}[t]
    \centering
    \includegraphics[width=\linewidth]{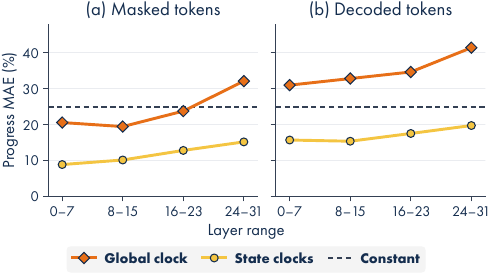}
    \vspace{-0.6cm}
    \caption{\textbf{A single clock does not fit both token states.} MAE of the denoising progress predicted from the attention outputs of LaViDa by the nearest clock vector, for \textit{(a)} masked and \textit{(b)} decoded tokens, averaged over groups of eight layers. On decoded tokens, the global clock is worse than the constant 50\% predictor (dashed), while state clocks are the most accurate on both.}
    \label{fig:state_clocks}
    \vspace{-0.4cm}
\end{figure}

Figure~\ref{fig:state_clocks} reports the results on LaViDa, averaging the errors within four groups of eight consecutive layers. The global clock is more accurate on masked tokens than on decoded ones in all groups: on the former, it improves over the constant predictor in the first three groups, whereas on the latter its error exceeds that of the constant predictor throughout. A clock shared by all positions is therefore not merely imprecise on decoded tokens, but misleading: the denoising progress is encoded by two clocks, not one.

\tit{State Clocks}
To account for this difference, we estimate two state clocks $\boldsymbol{\mu}_s(b,\ell)$, with $s\in\{\mathrm{masked},\mathrm{decoded}\}$, by restricting the average of Eq.~\ref{eq:global_clock} to positions in state $s$, and select the clock by the observed state of each token. As shown in Fig.~\ref{fig:state_clocks}, state clocks reduce the progress prediction error for both populations and across all layer groups, outperforming the global clock and the constant predictor.

\begin{table*}[t]
\centering
\caption{Results of \ours on mathematical and scientific reasoning, VQA with reasoning prompts, and instruction following (IF). For IF, $\Delta$ is computed on the mean of MIA and MM-IFEval.}
\label{tab:main_understanding}
\vspace{-0.2cm}
\setlength{\tabcolsep}{.45em}
\resizebox{\textwidth}{!}{
\begin{tabular}{l l c c c c c c c c c c c c c c c c c}
\toprule
& & \multicolumn{7}{c}{\textbf{Reasoning}} & \multicolumn{7}{c}{\textbf{VQA}} & \multicolumn{3}{c}{\textbf{IF}} \tabularnewline
\cmidrule(lr){3-9} \cmidrule(lr){10-16} \cmidrule(lr){17-19}
\textbf{Model} & \textbf{Config} & \makecell{Math\\Vision} & \makecell{SQA\\EA} & \makecell{SQA\\LEA} & \makecell{Math\\Verse} & \makecell{Math\\Vista} & \textbf{Avg} & \ensuremath{\Delta} & \makecell{Text\\VQA} & VQAv2 & \makecell{Doc\\VQA} & \makecell{Chart\\QA} & \makecell{Info\\VQA} & \textbf{Avg} & \ensuremath{\Delta} & MIA & \makecell{MM-\\IFEval} & \ensuremath{\Delta} \tabularnewline
\midrule
& Baseline & 9.11 & 59.69 & 52.50 & 17.46 & 24.80 & 32.71 & & 58.58 & 64.96 & 61.68 & \textbf{58.40} & 35.56 & 55.83 & & 42.76 & 24.40 & \tabularnewline
\rowcolor{blond!65}
\multirow{-2}{*}{\cellcolor{white}\shortstack[l]{LaViDa\\\cite{li2025lavida}}} & \textbf{Ours} & \textbf{10.86} & \textbf{64.60} & \textbf{60.04} & \textbf{19.54} & \textbf{32.30} & \textbf{37.47} & \inc{4.8} & \textbf{61.50} & \textbf{65.74} & \textbf{66.38} & 57.20 & \textbf{36.01} & \textbf{57.37} & \inc{1.5} & \textbf{47.38} & \textbf{26.99} & \inc{3.6} \tabularnewline
\midrule
& Baseline & 18.49 & 56.02 & 53.35 & 25.28 & 40.00 & 38.63 & & 39.70 & 50.04 & 45.53 & 46.40 & 26.34 & 41.60 & & 25.99 & 17.20 & \tabularnewline
\rowcolor{blond!65}
\multirow{-2}{*}{\cellcolor{white}\shortstack[l]{LaViDa-\\Reason~\cite{li2025lavida}}} & \textbf{Ours} & \textbf{19.64} & \textbf{68.96} & \textbf{67.58} & \textbf{26.47} & \textbf{46.50} & \textbf{45.83} & \inc{7.2} & \textbf{42.38} & \textbf{55.64} & \textbf{48.02} & \textbf{52.00} & \textbf{29.18} & \textbf{45.44} & \inc{3.8} & \textbf{29.13} & \textbf{18.53} & \inc{2.2} \tabularnewline
\midrule
& Baseline & \textbf{19.47} & \textbf{84.18} & 82.94 & 25.10 & 52.60 & 52.86 & & \textbf{68.92} & \textbf{71.08} & \textbf{85.01} & 74.60 & \textbf{67.27} & \textbf{73.37} & & 46.86 & 31.43 & \tabularnewline
\rowcolor{blond!65}
\multirow{-2}{*}{\cellcolor{white}\shortstack[l]{LLaDA-V\\\cite{you2026lladav}}} & \textbf{Ours} & 18.42 & 82.90 & \textbf{83.89} & \textbf{25.20} & \textbf{55.50} & \textbf{53.18} & \inc{0.3} & 67.26 & 70.36 & 84.07 & \textbf{76.60} & 65.39 & 72.74 & \dec{0.6} & \textbf{52.28} & \textbf{35.59} & \inc{4.8} \tabularnewline
\midrule
& Baseline & 10.36 & 47.79 & 46.50 & 15.69 & 27.20 & 29.51 & & 10.64 & 38.56 & \textbf{11.31} & 9.40 & 14.44 & 16.87 & & 35.39 & 19.53 & \tabularnewline
\rowcolor{blond!65}
\multirow{-2}{*}{\cellcolor{white}\shortstack[l]{MMaDA-\\MixCoT~\cite{yang2025mmada}}} & \textbf{Ours} & \textbf{12.76} & \textbf{52.31} & \textbf{52.55} & \textbf{21.73} & \textbf{31.10} & \textbf{34.09} & \inc{4.6} & \textbf{10.66} & \textbf{47.40} & 11.17 & \textbf{9.80} & \textbf{15.30} & \textbf{18.87} & \inc{2.0} & \textbf{39.94} & \textbf{20.75} & \inc{2.9} \tabularnewline
\midrule
& Baseline & 15.23 & \textbf{84.04} & \textbf{84.04} & 29.87 & \textbf{55.30} & 53.69 & & \textbf{56.18} & 67.06 & 69.69 & 45.20 & 43.22 & 56.27 & & 53.53 & 29.62 & \tabularnewline
\rowcolor{blond!65}
\multirow{-2}{*}{\cellcolor{white}\shortstack[l]{LaViDa-O\\\cite{li2026lavidao}}} & \textbf{Ours} & \textbf{18.09} & 83.94 & 83.79 & \textbf{30.15} & 53.90 & \textbf{53.97} & \inc{0.3} & 53.92 & \textbf{67.20} & \textbf{71.12} & \textbf{68.00} & \textbf{43.52} & \textbf{60.75} & \inc{4.5} & \textbf{59.22} & \textbf{32.41} & \inc{4.2} \tabularnewline
\bottomrule
\end{tabular}
}
\vspace{-0.4cm}
\end{table*}

\subsection{Denoising Residuals}
\vspace{-0.1cm}
\label{sec:denoising_residuals}
\ours combines the two findings (Fig.~\ref{fig:method}, right): before adding the attention output of the previous step to the current one, it subtracts the state clock that matches the token state and denoising progress at which that output was computed. Formally, Eq.~\ref{eq:full_residual} becomes
\vspace{-0.10cm}
\begin{equation}
\begin{gathered}
    \hat{\mathbf{a}}_{\ell,i}^{(t)}
    =
    \mathbf{a}_{\ell,i}^{(t)}
    +
    \beta \tilde{\mathbf{a}}_{\ell,i}^{(t-1)}, \text{where}\\
     \quad
    \tilde{\mathbf{a}}_{\ell,i}^{(t-1)}
    =
    \mathbf{a}_{\ell,i}^{(t-1)}
    -
    \boldsymbol{\mu}_{s_i^{(t-1)}}\!
    \left(b(\tau^{(t-1)}),\ell\right)
\end{gathered}
\label{eq:denoising_residual}
\vspace{-0.25cm}
\end{equation}
where $s_i^{(t-1)}\in\{\mathrm{masked},\mathrm{decoded}\}$ denotes the state of token position $i$ at the input of step $t-1$.

\tit{Interpretation}
The state clock $\boldsymbol{\mu}_s(b,\ell)$ is obtained by averaging the attention outputs of layer $\ell$ over calibration positions in state $s$ and progress bin $b$. The residual $\tilde{\mathbf{a}}_{\ell,i}^{(t-1)}$ in Eq.~\ref{eq:denoising_residual} therefore captures how an activation differs from this average at the same state and stage of denoising, retaining input-specific information. \ours thus keeps what the model has computed for this sample, and drops the shared component carrying its clock. We verify experimentally that the gains vanish when the carried activations come from another sample or are replaced by noise (further details are provided in the supplementary material).

\section{Experiments}
\vspace{-0.1cm}
\subsection{Experimental Setup}
\label{sec:experimental_details}
\tinytit{Models}
For multimodal understanding, we evaluate five models, covering both understanding-only and unified architectures: LaViDa~\cite{li2025lavida}, LaViDa-Reason~\cite{li2025lavida}, LLaDA-V~\cite{you2026lladav}, MMaDA-MixCoT~\cite{yang2025mmada}, and LaViDa-O~\cite{li2026lavidao}. For image generation, we evaluate five unified models: MMaDA-Base~\cite{yang2025mmada}, MMaDA-MixCoT, LaViDa-O, Dynin-Omni~\cite{kim2026dynin}, and Lumina-DiMOO~\cite{xin2025lumina}. Each model is used with its official prompts, decoding strategy, and generation settings, activating its native reasoning where present.

\tit{Benchmarks and Evaluation Protocol}
We evaluate understanding on mathematical and scientific reasoning benchmarks (MathVision~\cite{wang2024mathvision}, ScienceQA~\cite{lu2022scienceqa} in both the explanation-answer (EA) and lecture-explanation-answer (LEA) settings, MathVerse~\cite{zhang2024mathverse}, and MathVista~\cite{lu2024mathvista}), on general VQA benchmarks evaluated under reasoning prompts (TextVQA~\cite{singh2019textvqa}, VQAv2~\cite{goyal2017vqav2}, DocVQA~\cite{mathew2021docvqa}, ChartQA~\cite{masry2022chartqa}, and InfoVQA~\cite{mathew2022infovqa}), and on instruction-following benchmarks (MIA-Bench~\cite{qian2025miabench}, MIA in the tables, and MM-IFEval~\cite{ding2025mmifeval}). We use each benchmark prescribed prompts and, for VQA, the reasoning prompts of LMMs-Eval~\cite{zhang2025lmmseval}. Answers are extracted with Qwen3.8 27B~\cite{qiu2026designqwen3.8} and scored with the official protocol of each benchmark, and the same model acts as judge for instruction following (further details are provided in the supplementary material). Image generation is evaluated on GenEval~1~\cite{ghosh2023geneval}, GenEval~2~\cite{kamath2025geneval2}, and DPG-Bench~\cite{hu2024dpg}.

\tit{Implementation Details}
Unless otherwise stated, the maximum generation length is 256 tokens for reasoning, 128 for general VQA, and 1024 for instruction following, with one token decoded per step; block sizes are reported in the supplementary. \ours is applied at every layer, to all response positions for understanding and to the generated visual positions of both the conditional and unconditional branches for generation. We set $\beta=0.3$ for understanding, selected on M$^3$CoT~\cite{chen2024m3cot} as a held-out validation benchmark. 
For competitors (Sec.~\ref{sec:competitors}), we use the original hyperparameters reported for the same model, when available. For LaViDa, we tune the hyperparameters of ST-Veto, PSP, and PSP+VRG on the M$^3$CoT validation set. Latency measured on an NVIDIA A100 GPU with a batch size of 1. Further details are provided in the supplementary material.

\tit{Clock Calibration}
For each model, the state clocks of Sec.~\ref{sec:clocks} are calibrated with $B=100$ bins on the attention outputs of every layer and step, collected while describing 500 GranD~\cite{rasheed2024grand} images in understanding, or generating images from 500 COCO~\cite{lin2014coco} captions in generation.

\subsection{Results on Multimodal Understanding}
\tinytit{Reasoning, VQA, and Instruction Following}
We first assess whether reusing past computation improves the responses of multimodal diffusion models on reasoning, VQA, and instruction-following benchmarks. Results are reported in Table~\ref{tab:main_understanding}, where each model is evaluated with and without \ours. As shown, \ours improves the average reasoning accuracy of all five models, with the largest gains for LaViDa-Reason, LaViDa, and MMaDA-MixCoT (from 38.6 to 45.8, from 32.7 to 37.5, and from 29.5 to 34.1, respectively). Gains on individual benchmarks are even larger, reaching $14.2$ and $12.9$ points on ScienceQA LEA and EA for LaViDa-Reason, and $7.5$ points on MathVista for LaViDa. Since ScienceQA LEA requires the longest responses, reuse appears most beneficial for long chains of reasoning.

\begin{table*}[t]
\centering
\caption{Results of \ours under parallel decoding, with $K$ tokens decoded per step.}
\label{tab:parallel}
\vspace{-0.2cm}
\setlength{\tabcolsep}{.75em}
\resizebox{\textwidth}{!}{
\begin{tabular}{l l c c c c c c c c c c c c c c}
\toprule
& & \multicolumn{7}{c}{\textbf{Reasoning: Parallel \ensuremath{K=2}}} & \multicolumn{7}{c}{\textbf{Reasoning: Parallel \ensuremath{K=4}}} \tabularnewline
\cmidrule(lr){3-9} \cmidrule(lr){10-16}
\textbf{Model} & \textbf{Config} & \makecell{Math\\Vision} & \makecell{SQA\\EA} & \makecell{SQA\\LEA} & \makecell{Math\\Verse} & \makecell{Math\\Vista} & \textbf{Avg} & \ensuremath{\Delta} & \makecell{Math\\Vision} & \makecell{SQA\\EA} & \makecell{SQA\\LEA} & \makecell{Math\\Verse} & \makecell{Math\\Vista} & \textbf{Avg} & \ensuremath{\Delta} \tabularnewline
\midrule
& Baseline & 6.48 & 56.27 & 43.08 & 12.77 & 19.70 & 27.66 & & 2.04 & 47.55 & 38.97 & 3.25 & 10.80 & 20.52 & \\
\rowcolor{blond!65}
\multirow{-2}{*}{\cellcolor{white}\makecell[l]{LaViDa\\\cite{li2025lavida}}} & \textbf{Ours} & \textbf{9.18} & \textbf{62.87} & \textbf{52.95} & \textbf{16.85} & \textbf{29.60} & \textbf{34.29} & \inc{6.6} & \textbf{3.91} & \textbf{52.55} & \textbf{45.71} & \textbf{7.18} & \textbf{19.30} & \textbf{25.73} & \inc{5.2} \\
\midrule
\cellcolor{white}LaViDa- & Baseline & 18.42 & 58.50 & 58.85 & 25.38 & 43.20 & 40.87 & & 14.34 & 54.83 & 54.54 & 21.09 & 38.40 & 36.64 & \\
\rowcolor{blond!65}
\cellcolor{white}Reason~\cite{li2025lavida} & \textbf{Ours} & \textbf{19.41} & \textbf{70.55} & \textbf{67.08} & \textbf{26.50} & \textbf{45.70} & \textbf{45.85} & \inc{5.0} & \textbf{17.83} & \textbf{62.27} & \textbf{60.24} & \textbf{24.39} & \textbf{41.70} & \textbf{41.29} & \inc{4.6} \\
\midrule
& Baseline & 17.76 & 82.85 & \textbf{83.04} & 24.19 & 54.50 & 52.47 & & 14.54 & \textbf{83.14} & 83.34 & 24.70 & \textbf{55.30} & 52.20 & \\
\rowcolor{blond!65}
\multirow{-2}{*}{\cellcolor{white}\makecell[l]{LLaDA-V\\\cite{you2026lladav}}} & \textbf{Ours} & \textbf{18.03} & \textbf{83.84} & 82.50 & \textbf{25.13} & \textbf{55.10} & \textbf{52.92} & \inc{0.5} & \textbf{17.43} & 82.70 & \textbf{84.58} & \textbf{25.91} & 54.90 & \textbf{53.11} & \inc{0.9} \\
\midrule
\cellcolor{white}MMaDA- & Baseline & 9.80 & 47.25 & 44.27 & 16.09 & 28.20 & 29.12 & & 7.83 & 38.08 & 37.58 & 14.04 & 22.10 & 23.92 & \\
\rowcolor{blond!65}
\cellcolor{white}MixCoT~\cite{yang2025mmada} & \textbf{Ours} & \textbf{12.40} & \textbf{51.61} & \textbf{51.91} & \textbf{20.28} & \textbf{30.80} & \textbf{33.40} & \inc{4.3} & \textbf{9.80} & \textbf{43.38} & \textbf{41.40} & \textbf{16.83} & \textbf{26.90} & \textbf{27.66} & \inc{3.7} \\
\midrule
& Baseline & 15.76 & 82.10 & 80.47 & 27.99 & \textbf{52.70} & 51.80 & & 13.88 & 73.67 & 73.72 & 26.50 & 47.70 & 47.10 & \\
\rowcolor{blond!65}
\multirow{-2}{*}{\cellcolor{white}\makecell[l]{LaViDa-O\\\cite{li2026lavidao}}} & \textbf{Ours} & \textbf{17.60} & \textbf{83.79} & \textbf{82.75} & \textbf{29.26} & 52.40 & \textbf{53.16} & \inc{1.4} & \textbf{15.23} & \textbf{79.52} & \textbf{80.32} & \textbf{28.91} & \textbf{50.50} & \textbf{50.90} & \inc{3.8} \\
\bottomrule
\end{tabular}}
\vspace{-0.4cm}
\end{table*}

The benefits extend to VQA under reasoning prompts, where \ours improves the average accuracy of four of the five models (\eg~from 56.3 to 60.8 for LaViDa-O, from 41.6 to 45.4 for LaViDa-Reason, and from 16.9 to 18.9 for MMaDA-MixCoT).

Finally, \ours improves instruction following for every model on both benchmarks, with the largest gains on MIA-Bench (\eg~from 53.5 to 59.2 for LaViDa-O and from 46.9 to 52.3 for LLaDA-V). This suggests that the information carried across steps also helps the model comply with the requested constraints. Overall, \ours improves reasoning, VQA, and instruction following without any training.

\tit{Parallel Decoding}
Diffusion language models can decode several tokens per step, trading accuracy for speed. We therefore evaluate \ours with $K=2$ and $K=4$ tokens per step under the same 256-token budget, \ie~with half and one quarter of the denoising steps, and report the results in Table~\ref{tab:parallel}. As shown, \ours improves the average reasoning accuracy of all five models at both rates, with the largest gains on LaViDa (from 27.7 to 34.3 at $K=2$ and from 20.5 to 25.7 at $K=4$).

Moreover, these gains offset much of the accuracy lost with fewer steps. With half the steps, four of the five models with \ours match or surpass their single-token baseline of Table~\ref{tab:main_understanding} (\eg~from 32.7 to 34.3 for LaViDa and from 38.6 to 45.8 for LaViDa-Reason), and LaViDa-Reason and LLaDA-V still exceed it with one quarter of the steps. This suggests that the carried information compensates in part for fewer refinement iterations, making \ours a natural complement to parallel decoding.

\subsection{Comparison with Training-Free Methods}
\vspace{-0.1cm}
\label{sec:competitors}
We compare \ours with recent training-free methods that intervene within each denoising step: \textit{(i)} MPD-PAC~\cite{hong2026mpdpac}, which suppresses mask-prior components in hidden representations and rescales positional attention, \textit{(ii)} PSP~\cite{kim2026pspvrg}, which penalizes later positions early in decoding to discourage premature answers, and its variant PSP+VRG, which adds visual guidance through an extra image-free forward pass, and \textit{(iii)} ST-Veto~\cite{kim2026stveto}, which vetoes temporally unstable or weakly grounded token commitments. For a fair comparison, all methods are run on LaViDa and MMaDA-MixCoT with the same inputs, prompts, generation length, and number of tokens per step.

Results are reported in Table~\ref{tab:competitors_main} in terms of average reasoning accuracy over the five evaluations of Table~\ref{tab:main_understanding}. As shown, \ours achieves the best results on MMaDA-MixCoT for all values of $K$, outperforming PSP+VRG, the strongest competitor on this model (\eg~34.1 \vs~30.8 at $K=1$ and 33.4 \vs~29.9 at $K=2$). On LaViDa, \ours is the best method at $K=4$ and $K=2$ (25.7 \vs~24.1 and 34.3 \vs~34.2 for MPD-PAC), and the second best at $K=1$, where MPD-PAC performs best (38.5 \vs~37.5). 
Notably, existing interventions strongly depend on the backbone: MPD-PAC improves LaViDa but not MMaDA-MixCoT, PSP+VRG improves MMaDA-MixCoT but severely degrades LaViDa (\eg~from 32.7 to 20.9 at $K=1$), and PSP and ST-Veto remain close to the baseline on both models. In contrast, \ours improves over the baseline in all six settings and yields the highest average gain on both models, without any additional forward pass. This suggests that reusing past computation addresses a limitation shared by diffusion backbones, rather than a failure specific to a single model.

\begin{table}[t]
\centering
\caption{Comparison with training-free decoding methods under single-token and parallel decoding. $\Delta$ is the average gain over the baseline across the three values of $K$. Best results are in bold, second best underlined, and \textsuperscript{\dag} marks the additional image-free forward pass of PSP+VRG.}
\label{tab:competitors_main}
\vspace{-0.2cm}
\setlength{\tabcolsep}{.22em}
\resizebox{\columnwidth}{!}{%
\begin{tabular}{lcccccccc}
\toprule
& \multicolumn{4}{c}{\textbf{LaViDa}~\cite{li2025lavida}} & \multicolumn{4}{c}{\textbf{MMaDA-MixCoT}~\cite{yang2025mmada}} \\
\cmidrule(lr){2-5}\cmidrule(lr){6-9}
\textbf{Method} & $K=1$ & $K=2$ & $K=4$ & $\Delta$
                & $K=1$ & $K=2$ & $K=4$ & $\Delta$ \\
\midrule
Baseline & 32.71 & 27.66 & 20.52 & --
         & 29.51 & 29.12 & 23.92 & -- \\
\midrule
ST-Veto~\cite{kim2026stveto}
    & 32.61 & 27.47 & 20.76 & \deczero
    & 29.61 & 28.81 & 24.63 & \inc{0.2} \\
PSP~\cite{kim2026pspvrg}
    & 33.76 & 27.81 & 20.73 & \inc{0.5}
    & 29.49 & 28.59 & 24.36 & \deczero \\
PSP$+$VRG\textsuperscript{\dag}~\cite{kim2026pspvrg}
    & 20.86 & 15.00 & 10.26 & \dec{11.6}
    & 30.75 & 29.88 & \underline{27.01} & \inc{1.7} \\
MPD-PAC~\cite{hong2026mpdpac}
    & \textbf{38.48} & \underline{34.20} & \underline{24.11} & \inc{5.3}
    & 29.62 & 28.59 & 23.26 & \dec{0.4} \\
\midrule
Full Residual
    & 35.95 & 30.55 & 22.80 & \inc{2.8}
    & \underline{32.61} & \underline{31.04} & 26.58 & \inc{2.6} \\
\rowcolor{blond!65}
\textbf{Ours}
    & \underline{37.47} & \textbf{34.29} & \textbf{25.73} & \inc{5.5}
    & \textbf{34.09} & \textbf{33.40} & \textbf{27.66} & \inc{4.2} \\
\bottomrule
\end{tabular}%
}
\vspace{-0.4cm}
\end{table}

\subsection{Results on Image Generation}
\vspace{-0.1cm}
We further evaluate whether \ours transfers to image generation, where it carries the attention outputs of generated visual tokens across steps. Results are reported in Table~\ref{tab:generation_two_clocks}. In this setting, \ours improves the average score of four of the five unified models, with the largest gains for MMaDA-MixCoT (from 44.4 to 45.8), Dynin-Omni (from 59.7 to 60.9), and MMaDA-Base (from 44.4 to 45.3). Both MMaDA variants improve on all three benchmarks, and Dynin-Omni gains $2.6$ points on GenEval~1.
Improvements are most consistent on GenEval, where four models gain on GenEval~1 and all five gain on GenEval~2, suggesting that reusing past computation especially benefits compositional generation. On DPG-Bench, gains are limited to the two MMaDA variants, while the other models show small decreases of at most $0.25$ points. LaViDa-O is the only model whose average decreases (from 64.8 to 64.5), mainly on GenEval~1 and on DPG-Bench. Overall, these results show that cross-step activation reuse transfers to visual-token generation, although its benefits depend on the architecture.
\begin{table}[t]
\centering
\caption{Results of \ours on image generation with $\beta=0.1$. For GenEval~2 we report the geometric mean, and DPG denotes DPG-Bench.}
\label{tab:generation_two_clocks}
\vspace{-0.2cm}
\setlength{\tabcolsep}{.38em}
\resizebox{\columnwidth}{!}{%
\begin{tabular}{llccccc}
\toprule
\textbf{Model} & \textbf{Config}
& \textbf{GenEval~1} & \textbf{GenEval~2} & \textbf{DPG}
& \textbf{Avg} & $\Delta$ \\
\midrule
MMaDA- & Baseline
& 52.13 & 11.08 & 69.87 & 44.36 & \\
\rowcolor{blond!65}
\cellcolor{white}Base~\cite{yang2025mmada} & \textbf{Ours}
& \textbf{52.74} & \textbf{12.33}
& \textbf{70.83} & \textbf{45.30} & \inc{0.9}\\
\midrule
MMaDA- & Baseline
& 51.60 & 11.85 & 69.88 & 44.44 & \\
\rowcolor{blond!65}
\cellcolor{white}MixCoT~\cite{yang2025mmada} & \textbf{Ours}
& \textbf{53.37} & \textbf{12.84}
& \textbf{71.07} & \textbf{45.76} & \inc{1.3} \\
\midrule
& Baseline
& \textbf{82.09} & 29.11
& \textbf{83.18} & \textbf{64.79} & \\
\rowcolor{blond!65}
\multirow{-2}{*}{\cellcolor{white}\makecell[l]{LaViDa-O\\\cite{li2026lavidao}}}
& \textbf{Ours}
& 81.03 & \textbf{29.67}
& 82.93 & 64.54 & \dec{0.3}\\
\midrule
Dynin- & Baseline
& 81.86 & 12.15 & \textbf{85.05} & 59.69 & \\
\rowcolor{blond!65}
\cellcolor{white}Omni~\cite{kim2026dynin} & \textbf{Ours}
& \textbf{84.42} & \textbf{13.47}
& 84.89 & \textbf{60.93} & \inc{1.2} \\
\midrule
Lumina- & Baseline
& 86.41 & 31.14 & \textbf{83.53} & 67.03 & \\
\rowcolor{blond!65}
\cellcolor{white}DiMOO~\cite{xin2025lumina} & \textbf{Ours}
& \textbf{86.98} & \textbf{31.92}
& 83.42 & \textbf{67.44} & \inc{0.4}\\
\bottomrule
\end{tabular}%
}
\vspace{-0.4cm}
\end{table}
\begin{table*}[t]
\centering
\caption{Ablation of \ours on LaViDa and MMaDA-MixCoT; best results per group in bold, final configuration highlighted.}
\label{tab:ablation_main}
\vspace{-0.2cm}
\setlength{\tabcolsep}{.75em}
\resizebox{\textwidth}{!}{
\begin{tabular}{c l *{14}{c}}
\toprule
& & \multicolumn{7}{c}{\textbf{LaViDa}~\cite{li2025lavida}}
    & \multicolumn{7}{c}{\textbf{MMaDA-MixCoT}~\cite{yang2025mmada}} \tabularnewline
\cmidrule(lr){3-9} \cmidrule(lr){10-16}
\textbf{Ablation} & \textbf{Config}
& \makecell{Math\\Vision} & \makecell{SQA\\EA} & \makecell{SQA\\LEA} & \makecell{Math\\Verse} & \makecell{Math\\Vista} & \textbf{Avg} & $\Delta$
& \makecell{Math\\Vision} & \makecell{SQA\\EA} & \makecell{SQA\\LEA} & \makecell{Math\\Verse} & \makecell{Math\\Vista} & \textbf{Avg} & $\Delta$ \tabularnewline
\midrule
\multicolumn{2}{l}{Baseline}
& 9.11 & 59.69 & 52.50 & 17.46 & 24.80 & 32.71 &
& 10.36 & 47.79 & 46.50 & 15.69 & 27.20 & 29.51 & \tabularnewline
\midrule

\multirow{3}{*}{Method}
& Full Residual
& 10.07 & 64.35 & 57.36 & 19.26 & 28.70 & 35.95 & \inc{3.2}
& 11.48 & 51.17 & 50.37 & 19.01 & 31.00 & 32.61 & \inc{3.1} \tabularnewline
& Global Clock
& 10.20 & \textbf{65.54} & 58.75 & 18.96 & 30.00 & 36.69 & \inc{4.0}
& 11.78 & 51.41 & 50.52 & 20.48 & \textbf{32.30} & 33.30 & \inc{3.8} \tabularnewline
\rowcolor{blond!65}
\cellcolor{white} & State Clocks
& \textbf{10.86} & 64.60 & \textbf{60.04} & \textbf{19.54} & \textbf{32.30} & \textbf{37.47} & \inc{4.8}
& \textbf{12.76} & \textbf{52.31} & \textbf{52.55} & \textbf{21.73} & 31.10 & \textbf{34.09} & \inc{4.6} \tabularnewline
\midrule
& $\beta=0.1$
& 9.44 & 62.27 & 59.59 & 19.09 & 28.80 & 35.84 & \inc{3.1}
& 11.68 & 51.31 & 49.78 & 18.55 & \textbf{32.20} & 32.70 & \inc{3.2} \tabularnewline
& $\beta=0.2$
& 9.87 & 64.20 & \textbf{60.24} & \textbf{19.62} & 31.80 & 37.15 & \inc{4.4}
& 11.64 & \textbf{52.90} & 52.31 & 20.66 & 31.50 & 33.80 & \inc{4.3} \tabularnewline
\rowcolor{blond!65}
\cellcolor{white}& $\beta=0.3$
& \textbf{10.86} & 64.60 & 60.04 & 19.54 & \textbf{32.30} & \textbf{37.47} & \inc{4.8}
& \textbf{12.76} & 52.31 & \textbf{52.55} & \textbf{21.73} & 31.10 & \textbf{34.09} & \inc{4.6} \tabularnewline
\multirow{-4}{*}{$\beta$}& $\beta=0.5$
& 9.34 & \textbf{66.48} & 59.35 & 19.47 & 31.60 & 37.25 & \inc{4.5}
& 12.04 & 49.08 & 48.49 & 20.10 & 32.10 & 32.36 & \inc{2.9} \tabularnewline
\midrule

& MLP
& 9.41 & 54.83 & 47.30 & 17.84 & 27.90 & 31.46 & \dec{1.3}
& 8.49 & 44.32 & 44.52 & 17.01 & 27.70 & 28.41 & \dec{1.1} \tabularnewline
\rowcolor{blond!65}\multirow{-2}{*}{\cellcolor{white}Site}
& Attention
& \textbf{10.86} & \textbf{64.60} & \textbf{60.04} & \textbf{19.54} & \textbf{32.30} & \textbf{37.47} & \inc{4.8}
& \textbf{12.76} & \textbf{52.31} & \textbf{52.55} & \textbf{21.73} & \textbf{31.10} & \textbf{34.09} & \inc{4.6} \tabularnewline
\midrule

\multirow{3}{*}{\cellcolor{white}Tokens}
& Masked
& 9.61 & \textbf{65.00} & 58.65 & 17.94 & 31.50 & 36.54 & \inc{3.8}
& 12.63 & 51.71 & 51.46 & 21.29 & \textbf{32.80} & 33.98 & \inc{4.5} \tabularnewline
& Decoded
& 9.90 & 60.24 & 54.09 & 17.94 & 27.60 & 33.95 & \inc{1.2}
& 9.31 & 46.50 & 45.81 & 15.03 & 29.00 & 29.13 & \dec{0.4} \tabularnewline
\rowcolor{blond!65}
\cellcolor{white}& All
& \textbf{10.86} & 64.60 & \textbf{60.04} & \textbf{19.54} & \textbf{32.30} & \textbf{37.47} & \inc{4.8}
& \textbf{12.76} & \textbf{52.31} & \textbf{52.55} & \textbf{21.73} & 31.10 & \textbf{34.09} & \inc{4.6} \tabularnewline
\bottomrule
\end{tabular}
}
\vspace{-0.4cm}
\end{table*}

\subsection{Ablation Studies and Analyses}
\vspace{-0.1cm}
\label{sec:ablations}
To evaluate each design choice, we run ablation studies on LaViDa and MMaDA-MixCoT. Results are summarized in Table~\ref{tab:ablation_main}, where we vary \textit{(i)} the correction of carried activations, \textit{(ii)} the intervention site, \textit{(iii)} the token scope, and \textit{(iv)} the residual strength $\beta$.

\tit{Effectiveness of State Clocks}
As shown, propagating attention outputs without correction (Full Residual) already improves all benchmark scores over the baseline (\eg~from 32.7 to 36.0 on LaViDa and from 29.5 to 32.6 on MMaDA-MixCoT), confirming that past activations carry useful information. Subtracting a global clock further increases the average scores (36.7 and 33.3), but pooling masked and decoded tokens yields only a coarse estimate of their temporal component. Conditioning the clock on the token state gives the best results on both models (37.5 and 34.1) and outperforms uncorrected propagation on all ten benchmark scores, underscoring the need to remove the temporal information of past activations according to the token state.

\tit{Intervention Site and Token Scope}
Moving the intervention from the attention outputs to the MLP outputs reverses its effect, lowering the average score below the baseline (\eg~from 32.7 to 31.5 on LaViDa and from 29.5 to 28.4 on MMaDA-MixCoT), while intervening on attention outputs lets the following MLP process and refine the carried information. As for the token scope, restricting \ours to decoded positions yields limited or no gains (34.0 and 29.1), whereas restricting it to masked positions recovers most of the improvement (36.5 and 34.0). Applying it to all response positions gives the best results on both models, although the margin over masked positions is small on MMaDA-MixCoT. This suggests that decoded tokens, whose identities do not change, still propagate the carried information to the other positions through attention.

\tit{Varying the Residual Strength}
Both models improve over their baselines for all tested values of $\beta$ (averaging 35.8 to 37.5 on LaViDa and 32.4 to 34.1 on MMaDA-MixCoT), showing that the benefits of cross-step propagation are not tied to a specific coefficient. The highest value, $\beta=0.5$, reduces the gain on MMaDA-MixCoT (32.4 \vs~34.1), suggesting that an excessive reliance on carried activations limits the benefit of the intervention. Overall, $\beta=0.3$ provides the best results on both models, consistently with the value selected on M$^3$CoT (Sec.~\ref{sec:experimental_details}).

\tit{Reasoning Omission}
Diffusion language models can terminate prematurely or omit the requested reasoning~\cite{yeom2026answer,kim2026rainbow}. We measure this failure on a held-out subset of the ScienceQA validation split~\cite{lu2022scienceqa}, using Qwen3.8 27B as judge to identify responses that contain a final answer but no reasoning (further details are provided in the supplementary material). As shown in Fig.~\ref{fig:collapse}, \ours reduces this failure rate on both models, from 23.1\% to 19.5\% for LaViDa and from 11.3\% to 5.6\% for MMaDA-MixCoT. In contrast, the full residual raises it to 33.7\% on LaViDa, indicating that reusing past computation better promotes explicit reasoning once its temporal component is removed.

\begin{figure}[t]
\centering
\includegraphics[width=0.9\columnwidth]{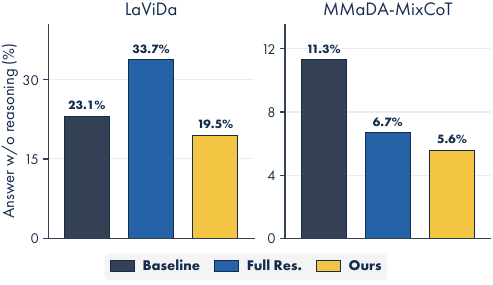}
\vspace{-0.2cm}
\caption{\textbf{\ours reduces reasoning omission.} Responses giving an answer without the requested reasoning (\%).}
\label{fig:collapse}
\vspace{-0.4cm}
\end{figure}

\tit{Computational Cost}
Finally, these benefits come at a limited cost: the additional latency is 3.4\,ms per denoising step for both LaViDa and MMaDA-MixCoT (8.9\% and 2.5\% of the per-sample inference time, respectively), and the memory overhead remains below 1\%. Unlike PSP+VRG~\cite{kim2026pspvrg}, \ours requires no additional forward pass, making it a practical drop-in improvement.

\section{Conclusion}
\vspace{-0.15cm}
We presented \ours, a training-free mechanism that lets multimodal diffusion language models reuse their own past computation. We showed that these models discard information they have already extracted, and that the carried activations also implicitly encode the denoising progress, differently for masked and decoded tokens. By preserving past computation while filtering out its temporal component, \ours improves reasoning and instruction following across five models, delivers substantial gains under parallel decoding, and extends to image generation, without training or architectural changes.

\section*{Acknowledgments}
This work has been supported by EU Horizon project ELLIOT (No. 101214398) and by the EuroHPC JU project IT4LIA (No. 101234224). We also acknowledge CINECA for the availability of high-performance computing resources under the ISCRA initiative.

{
    \small
    \bibliographystyle{ieeenat_fullname}
    \bibliography{bibliography}
}

\clearpage
\maketitlesupplementary
\appendix
\setcounter{tocdepth}{2}
\tableofcontents
\suppressfloats[t]

\section{Algorithms}
\label{sec:supp_algorithms}
In this section, we detail how state clocks are calibrated and used at inference, first for multimodal understanding and then for image generation. For understanding, Algorithm~\ref{alg:calibration} summarizes the calibration of Sec.~\ref{sec:clocks}, which runs once per model before any evaluation, while Algorithm~\ref{alg:inference} shows how the clocks enter the denoising loop of Sec.~\ref{sec:denoising_residuals}. Finally, we describe how both procedures are adapted to image generation, where the model produces image codes instead of text.

\begin{algorithm}[t]
\small
\algrenewcommand\algorithmicrequire{\textbf{Input:}}
\algrenewcommand\algorithmicensure{\textbf{Output:}}
\caption{State-clock calibration}
\label{alg:calibration}
\begin{algorithmic}[1]
\Require model $\mllm$ ($L$ layers), calibration set $\mathcal{D}_{\text{cal}}$, bins $B$
\Ensure state clocks $\boldsymbol{\mu}_s(b,\ell)$, $s\in\{\mathrm{masked},\mathrm{decoded}\}$
\State $\mathbf{S}_s(b,\ell) \leftarrow \mathbf{0}$, $n_s(b,\ell) \leftarrow 0$
\For{each image in $\mathcal{D}_{\text{cal}}$}
    \State generate a description with standard decoding
    \For{each step $t$, layer $\ell$, response position $i$}
        \State $s \leftarrow s_i^{(t)}$, $b \leftarrow b(\tau^{(t)})$ \hfill $\triangleright$ state, progress bin
        \State $\mathbf{S}_s(b,\ell) \mathrel{+}= \mathbf{a}_{\ell,i}^{(t)}$, $n_s(b,\ell) \mathrel{+}= 1$
    \EndFor
\EndFor
\State $\boldsymbol{\mu}_s(b,\ell) \leftarrow \mathbf{S}_s(b,\ell)/n_s(b,\ell)$ \hfill $\triangleright$ Eq.~\ref{eq:global_clock}
\State \Return $\boldsymbol{\mu}_s$
\end{algorithmic}
\end{algorithm}

\begingroup
\makeatletter
\let\OriginalFloatMakebox\float@makebox
\def\float@makebox#1{%
  \vbox{\OriginalFloatMakebox{#1}\kern-15pt}%
}
\makeatother
\begin{algorithm}[t]
\small
\algrenewcommand\algorithmicrequire{\textbf{Input:}}
\algrenewcommand\algorithmicensure{\textbf{Output:}}
\caption{Inference with \ours}
\label{alg:inference}
\begin{algorithmic}[1]
\Require model $\mllm$ ($L$ layers), image $I$, prompt $\mathbf{p}$,
\Statex \hspace{\algorithmicindent}state clocks $\boldsymbol{\mu}_s$ (Alg.~\ref{alg:calibration}), strength $\beta$
\Ensure response $\mathbf{x}^{(T)}$
\State $\mathbf{x}^{(0)} \leftarrow (\mask,\dots,\mask)$
\For{$t = 0,\dots,T-1$}
    \For{$\ell = 1,\dots,L$}
        \State $\mathbf{a}_{\ell}^{(t)} \leftarrow$ pre-residual attention output of layer $\ell$
        \State store raw $\mathbf{a}_{\ell}^{(t)}$ for step $t+1$
        \If{$t>0$}
            \For{each response position $i$}
                \State $\tilde{\mathbf{a}}_{\ell,i}^{(t-1)} \leftarrow \mathbf{a}_{\ell,i}^{(t-1)} - \boldsymbol{\mu}_{s_i^{(t-1)}}\big(b(\tau^{(t-1)}),\ell\big)$
                \State $\mathbf{a}_{\ell,i}^{(t)} \leftarrow \mathbf{a}_{\ell,i}^{(t)} + \beta\,\tilde{\mathbf{a}}_{\ell,i}^{(t-1)}$ \hfill $\triangleright$ Eq.~\ref{eq:denoising_residual}
            \EndFor
        \EndIf
        \State continue the forward pass with $\mathbf{a}_{\ell}^{(t)}$
    \EndFor
    \State $\mathbf{x}^{(t+1)} \leftarrow$ commit proposals $\hat{x}_i^{(t)}$ selected by the unmasking policy
\EndFor
\State \Return $\mathbf{x}^{(T)}$
\end{algorithmic}
\end{algorithm}
\endgroup

\tit{Calibration}
Calibration runs the model with its standard decoding, without any intervention. While each calibration description is generated, we accumulate the attention output of every layer at every response position into the running sum $\mathbf{S}_s(b,\ell)$ of its state and progress bin, and count the contributions in $n_s(b,\ell)$. Each clock is therefore the mean of all attention outputs that share the same state, progress bin, and layer, across positions and calibration samples. As in~\cite{rulli2026subliminalclocks}, the intuition is that averaging over many samples suppresses the content specific to each image, prompt, and position, which varies across samples, while preserving the component shared by all outputs at the same denoising progress. We use $B$ uniform bins, assigning progress $\tau$ to bin $b(\tau)=\lfloor B\tau\rfloor$. For each layer, we thus store $B$ clock vectors for the masked state and $B$ for the decoded state, \ie, $2BL$ vectors per model. As progress is normalized by the response length, it is comparable across responses of different lengths. For understanding, we therefore use a single set of clocks per model for all tasks, generation lengths, and numbers of tokens decoded per step.

\tit{Inference}
At inference, the attention output carried from step $t-1$ acts as a snapshot of the response at that step, which also records the clock of that moment. Before reusing it, we therefore subtract the clock corresponding to the state of each position and to the denoising progress at step $t-1$, and add the remainder to the current output, which already carries the clock of step $t$. \ours acts only on the response positions and leaves the image and prompt positions untouched. With a prefix cache, as in LaViDa, LaViDa-Reason, and LaViDa-O, these positions are computed once and reused at every step, so \ours remains compatible with it. In practice, everything \ours needs is already tracked by the decoder: it requires no additional forward pass, leaves the decoding schedule and unmasking policy unchanged, and only stores the clocks and the snapshot itself, \ie, the raw attention outputs of the previous step.

\tit{Image Generation}
For image generation, calibration and inference follow the same procedures, with the image codes in place of the response tokens. Given a COCO caption as prompt, the model generates the image codes with its standard decoding, and both the clocks and the residual involve only the image-code positions, while the prompt positions are left unchanged. The main difference comes from classifier-free guidance, which runs a conditional and an unconditional branch at every step. We treat them as two separate trajectories: each branch carries its own attention outputs and subtracts its own clocks, calibrated on the same branch, while both share the token states and the progress bin, as they see the same image codes.

\section{Additional Implementation Details}

\tit{Calibration Details}
For multimodal understanding, we estimate the clocks using images from the GranD dataset, prompting each model to generate a detailed image description. We use $B=100$ uniform progress bins and $128$ denoising steps for calibration, independently of the decoding configuration used at evaluation time. For image generation, clocks are calibrated once per model on $500$ COCO captions and used unchanged across GenEval~1, GenEval~2, and DPG-Bench.
For reproducibility, we report the Hugging Face identifiers of all model checkpoints used in our experiments. Understanding-only models include LLaDA-V~\cite{you2026lladav} (\nolinkurl{GSAI-ML/LLaDA-V}), LaViDa~\cite{li2025lavida} (\nolinkurl{jacklishufan/lavida-llada-v1.0-instruct}), and LaViDa-Reason~\cite{li2025lavida} (\nolinkurl{hbXNov/lavida-llada-reason}). Unified models include LaViDa-O~\cite{li2026lavidao} (\nolinkurl{jacklishufan/LaViDa-O-v1.0}), MMaDA-Base~\cite{yang2025mmada} (\nolinkurl{Gen-Verse/MMaDA-8B-Base}), MMaDA-MixCoT~\cite{yang2025mmada} (\nolinkurl{Gen-Verse/MMaDA-8B-MixCoT}), Dynin-Omni~\cite{kim2026dynin} (\nolinkurl{snu-aidas/Dynin-Omni}), and Lumina-DiMOO~\cite{xin2025lumina} (\nolinkurl{Alpha-VLLM/Lumina-DiMOO}).

\tit{Benchmark Details}
For mathematical reasoning, MathVision~\cite{wang2024mathvision} collects competition-level math problems grounded in visual contexts, MathVerse~\cite{zhang2024mathverse} focuses on the interpretation of mathematical diagrams, and MathVista~\cite{lu2024mathvista} spans diverse visual inputs, including charts, tables, and geometric figures. We use the MathVision test split ($3{,}040$ questions) and the \texttt{testmini} splits of MathVerse ($3{,}940$ questions, covering all problem versions) and MathVista ($1{,}000$ questions).

For scientific reasoning, we evaluate on the $2{,}017$ image questions in the ScienceQA test split~\cite{lu2022scienceqa} (ScienceQA-IMG). We evaluate the dataset in two target formats. In SQA-EA (Explanation-Answer), the model generates an explanation followed by its final answer. In SQA-LEA (Lecture-Explanation-Answer), it first provides the relevant scientific background, then gives an explanation and the final answer.
For visual question answering, VQAv2~\cite{goyal2017vqav2} covers general questions about natural images, while TextVQA~\cite{singh2019textvqa} requires reading text within the image. DocVQA~\cite{mathew2021docvqa}, ChartQA~\cite{masry2022chartqa}, and InfoVQA~\cite{mathew2022infovqa} assess understanding of documents, charts, and infographics, respectively. For all five, we use the $500$-question Lite subsets of LMMs-Eval~\cite{zhang2025lmmseval}.
For instruction following, we use MIA-Bench~\cite{qian2025miabench} ($400$ prompts) and MM-IFEval~\cite{ding2025mmifeval} ($400$ prompts). Both benchmarks assess whether a model response to an image-based prompt satisfies the requested constraints.

For image generation, GenEval~1~\cite{ghosh2023geneval} uses $553$ prompts with Mask2Former for object detection and CLIP for color classification. GenEval~2~\cite{kamath2025geneval2} decomposes $800$ compositional prompts into atomic questions scored by Qwen3-VL-8B-Instruct. DPG-Bench~\cite{hu2024dpg} pairs $1{,}065$ dense prompts with $14{,}392$ yes/no questions answered by mPLUG-large.

\tit{Evaluation Protocol}
All models are queried with their own chat template. For reasoning benchmarks, we use the prompts prescribed by each benchmark, and for VQA we adopt the reasoning prompts of LMMs-Eval~\cite{zhang2025lmmseval}, so that every response contains a reasoning trace before the answer. Since responses are free-form, we follow the LLM-based extraction adopted by MathVerse and MathVista and use Qwen3.8 27B~\cite{qiu2026designqwen3.8} (thinking disabled, greedy decoding) to extract the final answer, which we then score with the official metric of each benchmark, \ie, accuracy for the reasoning benchmarks, VQA accuracy for VQAv2 and TextVQA, ANLS for DocVQA and InfoVQA, and relaxed accuracy for ChartQA. For instruction following, we use the official prompts and evaluation criteria of both benchmarks, but replace the original GPT-4o judge with Qwen3.8 27B, keeping the rule-based checks of MM-IFEval, so that all evaluations rely on the same open-weight model. Finally, we enable the prefix cache for the models that support it (\ie, LaViDa, LaViDa-Reason, and LaViDa-O), as provided by their official implementations.

For image generation, we use each model prompt template and keep the resolution, sampler, guidance scale, and number of denoising steps fixed between the baseline and \ours. For all three benchmarks, we report the mean score over four seeds.

\begin{table}[t]
\centering
\caption{Reasoning omission rate (\%) by block size on 500 M$^3$CoT validation questions. Shading marks the block size used for each model.}
\label{tab:block_size}
\vspace{-0.2cm}
\small
\setlength{\tabcolsep}{.5em}
\begin{tabular*}{\columnwidth}{@{\extracolsep{\fill}}lcccc@{}}
\toprule
& \multicolumn{4}{c}{\textbf{Block size}} \\
\cmidrule(lr){2-5}
\textbf{Model} & 128 & 64 & 32 & 16 \\
\midrule
LaViDa~\cite{li2025lavida} & 63.0 & \cellcolor{blond!35}26.8 & 24.0 & 24.0 \\
MMaDA-MixCoT~\cite{yang2025mmada} & 61.2 & \cellcolor{blond!35}19.0 & 17.4 & 16.8 \\
LaViDa-O~\cite{li2026lavidao} & 63.2 & 57.0 & \cellcolor{blond!35}51.2 & 51.0 \\
LaViDa-Reason~\cite{li2025lavida} & \cellcolor{blond!35}2.4 & 0.0 & 0.0 & 0.0 \\
LLaDA-V~\cite{you2026lladav} & \cellcolor{blond!35}0.4 & 0.6 & 0.6 & 0.6 \\
\bottomrule
\end{tabular*}
\vspace{-0.45cm}
\end{table}

\tit{Block Size Choice}
All five models use a block size of $128$ tokens by default in their official inference configurations. In preliminary experiments with this setting, some models gave a final answer without the requested reasoning. To test which block size best accommodates reasoning, we evaluate all five baselines (without Denoising Residuals) with block sizes of $128$, $64$, $32$, and $16$ tokens on the same $500$ M$^3$CoT questions used to select $\beta$. For each model and block size, we report the fraction of responses that the judge in Sec.~\ref{sec:supp_omission} labels \texttt{NO REASONING}.
With blocks of $128$, three of the five models frequently omit the reasoning (Table~\ref{tab:block_size}). LaViDa and MMaDA-MixCoT do so in $63.0\%$ and $61.2\%$ of the responses, and halving the block to $64$ more than halves these rates, which drop by $36.2$ and $42.2$ points, respectively. 
Further reductions bring at most $2.8$ additional points, so we adopt blocks of $64$ for both models. LaViDa-O benefits less from smaller blocks: its omission rate decreases from $63.2\%$ to $57.0\%$ at $64$ and to $51.2\%$ at $32$, after which it saturates ($51.0\%$ at $16$). We thus use blocks of $32$ for LaViDa-O, although about half of its responses still lack an explicit reasoning trace. Finally, LaViDa-Reason and LLaDA-V already reason with blocks of $128$, omitting the reasoning in only $2.4\%$ and $0.4\%$ of the responses, and smaller blocks change these rates by at most $2.4$ points, so we keep the official block size for both. Unless otherwise stated, these block sizes are used in all understanding experiments and for all methods.

\begin{table}[t]
\centering
\caption{Sensitivity of \ours to the residual strength $\beta$ on 500 M$^3$CoT validation questions. We report judge accuracy (\%) and gains in points over the baseline ($\beta=0$).}
\label{tab:beta_sweep}
\vspace{-0.2cm}
\small
\setlength{\tabcolsep}{.5em}
\begin{tabular*}{\columnwidth}{@{\extracolsep{\fill}}lccccc@{}}
\toprule
& \multicolumn{5}{c}{Residual strength $\beta$} \\
\cmidrule(lr){2-6}
\textbf{Model} & 0.0 & 0.1 & 0.2 & 0.3 & 0.5 \\
\midrule
\multirow{2}{*}{LaViDa~\cite{li2025lavida}} & \multirow{2}{*}{33.4} & 34.2 & 37.8 & \textbf{39.4} & 38.0 \\
& & \inc{0.8} & \inc{4.4} & \inc{6.0} & \inc{4.6} \\
\midrule
\multirow{2}{*}{MMaDA-MixCoT~\cite{yang2025mmada}} & \multirow{2}{*}{22.4} & 27.8 & 29.2 & \textbf{30.4} & 25.8 \\
& & \inc{5.4} & \inc{6.8} & \inc{8.0} & \inc{3.4} \\
\bottomrule
\end{tabular*}
\vspace{-0.4cm}
\end{table}

\tit{Residual Strength Sweep} 
To select the residual strength $\beta$ for multimodal understanding, we evaluate \ours on $500$ questions from the M$^3$CoT validation split~\cite{chen2024m3cot}, using the block sizes selected above. Since M$^3$CoT consists of multiple-choice questions that require a reasoning chain, we adopt the SQA-EA prompt with $256$ tokens and $256$ denoising steps. As shown in Table~\ref{tab:beta_sweep}, every tested value improves over the baseline ($\beta=0$) on both LaViDa and MMaDA-MixCoT, and $\beta=0.3$ gives the highest accuracy on both, with gains of $6.0$ and $8.0$ points, respectively. We therefore use $\beta=0.3$ for all understanding models.

\tit{Reasoning Omission Judge}
\label{sec:supp_omission}
We measure reasoning omission on $1{,}000$ image questions sampled from the ScienceQA validation split~\cite{lu2022scienceqa}, using the SQA-EA prompt with $256$ tokens and $256$ denoising steps. We compare the baseline, the full residual (Eq.~\ref{eq:full_residual}), and \ours ($\beta=0.3$) on LaViDa and MMaDA-MixCoT. An \emph{answer without reasoning} is a response with an extracted answer that the judge labels \texttt{NO REASONING}. In a single user turn, we give Qwen3.8 27B the full SQA-EA prompt, without the image, and the model response (Fig.~\ref{fig:reasoning_judge_prompt}). We disable thinking and use greedy decoding constrained to the labels \texttt{REASONING} and \texttt{NO REASONING}.

\begin{figure}[t]
\centering
\fbox{\parbox{0.95\columnwidth}{\scriptsize\ttfamily
You will be given a question and a model response. The model was asked to reason step by step and then give its final answer. Do not solve the problem and do not judge whether the answer is correct.\\[0.6em]
Classify the response as REASONING or NO REASONING.\\
- NO REASONING: the response only states a final answer, or is empty.\\
- REASONING: anything else.\\
Directly output the category.\\[0.6em]
Question: \textit{\{question\}}\\[0.6em]
Model Response: \textit{\{response\}}
}}
\captionsetup{singlelinecheck=false}
\caption{\textbf{Prompt used to judge reasoning omission.} The judge sees the question and model response without the image.}
\label{fig:reasoning_judge_prompt}
\vspace{-0.5cm}
\end{figure}

To validate the judge, we asked human annotators to perform the same task on $250$ responses drawn from those included in Fig.~\ref{fig:collapse}, $50$ of which were labeled by all of them. Annotators received the same definition as the judge and saw only the question and the response, without the image, the model, the configuration, or the judge label. The judge agrees with the human labels with Cohen's $\kappa=0.79$, and annotators agree with each other with Fleiss' $\kappa=0.84$. Both values indicate at least substantial agreement~\cite{landis1977measurement}, and the judge is almost as consistent with humans as humans are with each other. The rates in Fig.~\ref{fig:collapse} therefore reflect reasoning omission as a human would assess it, and confirm that \ours reduces the share of answers without reasoning on both models.

\tit{Competitor Hyperparameters}
All competitors share the prompts, block sizes, generation length, and number of tokens per step of the baseline and \ours. On LaViDa, every method, including the baseline and \ours, runs with the prefix cache of LaViDa enabled, which stores the key-value states of the prompt and image across denoising steps. We build on the code released by the authors for MPD-PAC, while we implement PSP, PSP+VRG, and ST-Veto ourselves, as no public code is available.
On MMaDA-MixCoT, we use the hyperparameters reported by the authors of each method. On LaViDa, reported values are available only for MPD-PAC, which we use unchanged. For PSP, PSP+VRG, and ST-Veto, we instead select the hyperparameters on the same $500$ M$^3$CoT validation questions used to select $\beta$. Following the hyperparameter search proposed in the respective papers, we search the penalty strength $\gamma \in \{0.3, 0.5, 0.7\}$, the visual guidance scale $s_{\text{vrg}} \in \{0.5, 1.0\}$, and the veto threshold in $\{0.5, 1.0, 1.5\}$ times the median absolute deviation of the temporal-stability and visual-grounding scores. This yields $\gamma=0.5$ for PSP and PSP+VRG, $s_{\text{vrg}}=0.5$ for PSP+VRG, and a threshold of $1.0$ for ST-Veto.

\section{Additional Analyses of Activation Reuse}
\begin{figure}[t]
    \centering
    \includegraphics[width=\linewidth]{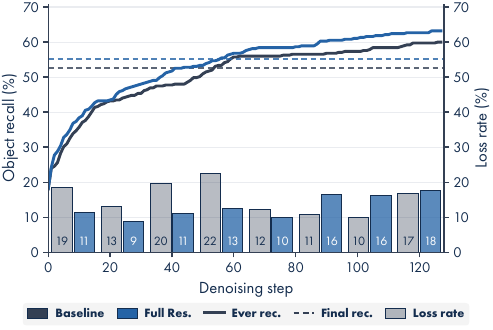}
    \caption{\textbf{Activation reuse reduces the loss of object mentions on MMaDA-MixCoT.} Ever (solid) and final (dashed) recall on the \textit{left} axis; per-bin loss rate (bars) on the \textit{right} axis. Results on the GranD test subset, without (Baseline) and with (Full Res.) the full residual.}
    \vspace{-0.1cm}
    \label{fig:loss_rate_mmada}
\end{figure}

\tit{Information Loss on MMaDA}
We repeat the analysis of Fig.~\ref{fig:loss_rate} on MMaDA-MixCoT, using the same $100$ GranD images, $128$ tokens, and $128$ denoising steps. As shown in Fig.~\ref{fig:loss_rate_mmada}, MMaDA-MixCoT also loses object mentions between consecutive steps: without intervention, $10\%$ -- $22\%$ of the objects proposed at masked positions disappear at the following step, depending on the bin. The full residual reduces the loss rate pooled over all steps from $16.4\%$ to $11.1\%$. The reduction is concentrated in the first $80$ steps, where the loss rate decreases in every bin, while in the last $48$ steps, when few masked positions remain, the loss rate increases. As a result, ever recall increases from $60.0\%$ to $63.2\%$ and final recall from $52.5\%$ to $55.2\%$. These results show that activations discarded by MMaDA-MixCoT during standard inference retain information that later steps can exploit.

\begin{table}[t]
\centering
\caption{Object hallucination and recall (\%) in final descriptions of 100 GranD test images, evaluated over the 80 COCO categories (128 tokens, 128 steps).}
\label{tab:hallucination_grand}
\vspace{-0.2cm}
\small
\setlength{\tabcolsep}{.3em}
\resizebox{\columnwidth}{!}{%
\begin{tabular}{@{}llccc@{}}
\toprule
\textbf{Model} & \textbf{Method} & $\mathrm{CHAIR}_i{\downarrow}$ & $\mathrm{CHAIR}_s{\downarrow}$ & Recall${\uparrow}$ \\
\midrule
 & Baseline & 19.82 & 20.00 & 27.22 \\
\rowcolor{blond!65}
\cellcolor{white}\multirow{-2}{*}{LaViDa~\cite{li2025lavida}}& Full Residual & \textbf{16.67} & \textbf{16.00} & \textbf{27.52} \\
\midrule
 & Baseline & 19.09 & \textbf{19.00} & 27.22 \\
\rowcolor{blond!65}
\cellcolor{white} \multirow{-2}{*}{MMaDA-MixCoT~\cite{yang2025mmada}}& Full Residual & \textbf{17.50} & \textbf{19.00} & \textbf{30.28} \\
\bottomrule
\end{tabular}%
}
\vspace{0.1cm}
\end{table}

\titnodot{Does Information Recovery Increase Hallucination?}
The full residual increases object recall in Fig.~\ref{fig:loss_rate}, but carrying activations across steps might also preserve objects that are not in the image. To verify this, we compute CHAIR~\cite{rohrbach2018chair} on the final descriptions of the same $100$ GranD images, mapping both the generated mentions and the GranD annotations to the $80$ COCO categories~\cite{lin2014coco} and their synonyms. CHAIR$_i$ is the fraction of mentions whose category is absent from the annotations, CHAIR$_s$ the fraction of descriptions with at least one such mention, and recall the fraction of annotated categories mentioned in each description. Since only COCO categories are considered, recall values are lower than those of Fig.~\ref{fig:loss_rate}.

As shown in Table~\ref{tab:hallucination_grand}, the full residual lowers CHAIR$_i$ on both models, from $19.8$ to $16.7$ on LaViDa and from $19.1$ to $17.5$ on MMaDA-MixCoT. CHAIR$_s$ decreases from $20.0$ to $16.0$ on LaViDa and is unchanged on MMaDA-MixCoT, while recall is stable on LaViDa and increases from $27.2$ to $30.3$ on MMaDA-MixCoT. Hence, the objects recovered by carrying past activations are not obtained at the cost of additional hallucinations.

\begin{table}[t]
\centering
\caption{Effect of mean centering on LaViDa reasoning accuracy (256 tokens, 256 steps, $\beta=0.3$ for residual methods). Gains are relative to the baseline.}
\vspace{-0.2cm}
\label{tab:online_mean}
\setlength{\tabcolsep}{.4em}
\resizebox{\columnwidth}{!}{%
\begin{tabular}{l c c c c c c c}
\toprule
\textbf{Method} & \makecell{Math\\Vision} & \makecell{SQA\\EA} & \makecell{SQA\\LEA} & \makecell{Math\\Verse} & \makecell{Math\\Vista} & \textbf{Avg} & $\Delta$ \\
\midrule
Baseline            & 9.11  & 59.69 & 52.50 & 17.46 & 24.80 & 32.71 & -- \\
Full Residual       & 10.07 & 64.35 & 57.36 & 19.26 & 28.70 & 35.95 & \inc{3.2} \\
Online mean         & 10.56 & 62.77 & 52.85 & 18.68 & 28.80 & 34.73 & \inc{2.0} \\
Online running mean & 9.97  & 61.77 & 53.00 & \textbf{19.62} & 32.20 & 35.31 & \inc{2.6} \\
\rowcolor{blond!65}
\textbf{Ours} & \textbf{10.86} & \textbf{64.60} & \textbf{60.04} & 19.54 & \textbf{32.30} & \textbf{37.47} & \inc{4.8} \\
\bottomrule
\end{tabular}}
\vspace{-0.3cm}
\end{table}

\tit{Losing Accuracy While Denoising}
Fig.~\ref{fig:loss_rate} shows that objects proposed during denoising can be lost before the final description. We test whether the same holds for answers to reasoning questions, using the $1{,}000$ ScienceQA-IMG validation questions of Sec.~\ref{sec:supp_omission} with the SQA-EA prompt, $256$ tokens, and $256$ denoising steps. At each step $t$, we build an intermediate response as in Sec.~\ref{sec:reuse} and extract its answer with Qwen3.8 27B. The step accuracy at $t$ is its accuracy, and the ever accuracy at $t$ is the fraction of questions answered correctly at least once up to $t$. We use the ever accuracy of the baseline as a common reference for all methods: for the baseline, its gap with the step accuracy counts the correct answers reached earlier but lost at the current step.

\begin{figure*}[t]
\centering
\includegraphics[width=\textwidth]{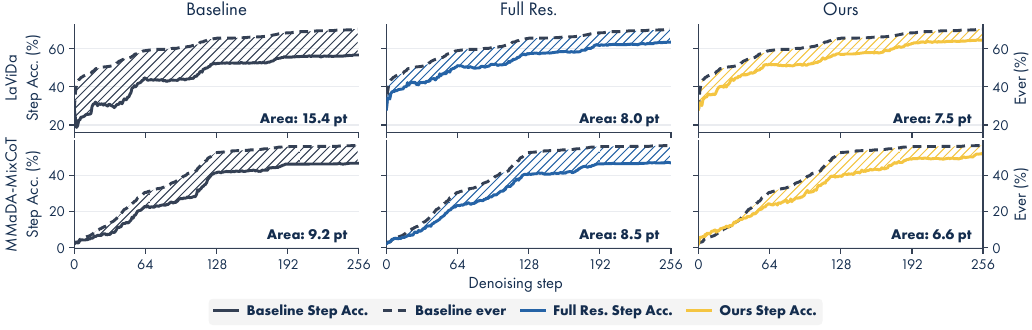}
\vspace{-0.6cm}
\caption{\textbf{Correct answers are found and lost during denoising.} Solid curves show each method's per-step accuracy (\emph{Step Acc.}) on 1{,}000 examples from the ScienceQA-IMG validation split (SQA-EA, 256 tokens, 256 steps). In every panel, the dashed curve shows the fraction of examples the baseline has answered correctly at least once by that step. Hatching marks the gap between the curves.}
\label{fig:ever_final}
\vspace{-0.2cm}
\end{figure*}

As shown in Fig.~\ref{fig:ever_final}, carrying past activations reduces this gap. Averaged over steps, it decreases from $15.4$ to $8.0$ points with the full residual and to $7.5$ points with \ours on LaViDa, and from $9.2$ to $8.5$ and $6.6$ points on MMaDA-MixCoT. As a result, final accuracy increases from $56.7\%$ to $63.4\%$ with the full residual and to $64.5\%$ with \ours on LaViDa, and from $46.6\%$ to $46.9\%$ and $51.7\%$ on MMaDA-MixCoT. Thus, reusing attention outputs from the previous step narrows the gap to the baseline ever accuracy on both models, \ours narrows it further.

\tit{Importance of Memory}
To assess whether the gains of \ours depend on sample-specific information carried across denoising steps, we compare three memory configurations: (\textit{i}) random Gaussian memory, matched to the clean-reference injection norm; (\textit{ii}) swapped memory, obtained from another sample of the same task; and (\textit{iii})  own memory, computed from the current image-question pair. 
As shown in Table~\ref{tab:memory_ablation}, own activations give the highest average accuracy in all four settings. With random noise, the gains vanish and accuracy returns to the level of the baseline (\eg, $32.9$ \vs $32.7$ on LaViDa with \ours). Swapped activations perform even worse and fall below the baseline in all cases (\eg, $27.1$ \vs $29.5$ on MMaDA-MixCoT with \ours), showing that coherent but unrelated information misleads the model more than noise. Hence, the improvements of \ours stem from the representations that the model has computed for the current sample, and not from injecting additional activations or norm-matched perturbations.

\begin{table*}[t]
\centering
\caption{Reasoning accuracy (\%) by memory source (256 tokens, 256 denoising steps, $\beta=0.3$). Own uses activations from the current sample and Swapped uses activations from another sample of the same task. Random uses norm-matched Gaussian noise, with scores averaged over three seeds.}
\label{tab:memory_ablation}
\vspace{-0.2cm}
\setlength{\tabcolsep}{.75em}
\resizebox{\textwidth}{!}{%
\begin{tabular}{ll*{12}{c}}
\toprule
& & \multicolumn{6}{c}{\textbf{LaViDa~\cite{li2025lavida}}}
  & \multicolumn{6}{c}{\textbf{MMaDA-MixCoT~\cite{yang2025mmada}}} \\
\cmidrule(lr){3-8}\cmidrule(lr){9-14}
\textbf{Method} & \textbf{Memory}
& \makecell{Math\\Vision} & \makecell{SQA\\EA} & \makecell{SQA\\LEA} & \makecell{Math\\Verse} & \makecell{Math\\Vista} & \textbf{Avg}
& \makecell{Math\\Vision} & \makecell{SQA\\EA} & \makecell{SQA\\LEA} & \makecell{Math\\Verse} & \makecell{Math\\Vista} & \textbf{Avg} \\
\midrule
\multirow{3}{*}{Full Residual}
& Swapped & 7.73 & 53.25 & 45.86 & 14.37 & 21.40 & 28.52
          & 8.22 & 41.40 & 37.04 & 15.18 & 24.20 & 25.21 \\
& Random  & 9.32 & 59.30 & 53.16 & 16.94 & 25.23 & 32.79
          & 9.82 & 46.84 & 44.32 & 15.57 & 28.10 & 28.93 \\
& Own     & \textbf{10.07} & \textbf{64.35} & \textbf{57.36} & \textbf{19.26} & \textbf{28.70} & \textbf{35.95}
          & \textbf{11.48} & \textbf{51.17} & \textbf{50.37} & \textbf{19.01} & \textbf{31.00} & \textbf{32.61} \\
\midrule
& Swapped & 8.65 & 56.57 & 48.24 & 16.42 & 26.30 & 31.24
          & 10.13 & 42.69 & 39.81 & 18.02 & 24.60 & 27.05 \\
& Random  & 9.20 & 59.58 & 52.70 & 17.01 & 26.13 & 32.93
          & 9.78 & 46.74 & 45.55 & 15.27 & 28.43 & 29.15 \\
\rowcolor{blond!65}
\cellcolor{white}\multirow{-3}{*}{\textbf{Ours}}
& Own     & \textbf{10.86} & \textbf{64.60} & \textbf{60.04} & \textbf{19.54} & \textbf{32.30} & \textbf{37.47}
          & \textbf{12.76} & \textbf{52.31} & \textbf{52.55} & \textbf{21.73} & \textbf{31.10} & \textbf{34.09} \\
\bottomrule
\end{tabular}%
}
\vspace{-0.25cm}
\end{table*}

\tit{Mean Centering}
\ours estimates the temporal component of attention outputs offline by averaging over $500$ GranD calibration samples. To test whether it can be estimated during generation, we replace $\boldsymbol{\mu}_s(b,\ell)$ in Eq.~\ref{eq:denoising_residual} with two sample-specific means. The \emph{online mean} averages attention outputs at layer $\ell$ over positions in state $s$ at the previous step, while the \emph{online running mean} averages this quantity over all previous steps, weighting each equally.
As shown in Table~\ref{tab:online_mean}, both online means improve over the LaViDa baseline but underperform the uncorrected full residual ($34.7$ and $35.3$ \vs $36.0$), while \ours reaches $37.5$. Hence, sample-specific centering is worse than applying no correction. A sample-specific mean captures both the temporal signal and sample content, so subtracting it removes information the residual is meant to carry. The running mean further mixes activations from different denoising stages. In contrast, calibrated clocks average across samples at matching token states and progress, suppressing sample-specific content while preserving the temporal component, consistent with the progress prediction results of Fig.~\ref{fig:state_clocks}.

\section{Additional Experimental Results}

\tit{Extended Results on Instruction Following}
Table~\ref{tab:instruction-following-1024} breaks down the instruction-following results of Table~\ref{tab:main_understanding}. On MIA-Bench, Describe, Mention, Length limit, Linguistics, and Grammar improve on every model, as do Intermediate and Complex instructions, with the largest gains on Perspective for MMaDA-MixCoT (from $16.7$ to $37.5$) and on Textual for LaViDa-O (from $46.8$ to $62.5$), and only isolated decreases elsewhere. 
On MM-IFEval, \ours improves both C-Level compliance and the overall average on every model, with P-Level gains of up to $6.1$ points on LLaDA-V.
\begin{table*}[t]
\centering
\caption{Instruction-following results on MIA and MM-IFEval at 1024 tokens. MIA difficulty levels are Basic (B), Intermediate (I), Advanced (A), Complex (C), and Creative (Cr); MM-IFEval levels are compose-level (C) and perception-level (P). Overall Avg is the equally weighted mean of the MIA and MM-IFEval averages. Deltas are relative to the corresponding baseline. Best results within each model are boldfaced.}
\label{tab:instruction-following-1024}
\vspace{-0.2cm}
\setlength{\tabcolsep}{.3em}
\resizebox{\textwidth}{!}{
\begin{tabular}{l l c c c c c c c c c c c c c c c c c c c c c}
\toprule
& & \multicolumn{15}{c}{\textbf{MIA}} & \multicolumn{4}{c}{\textbf{MM-IFEval}} & \multicolumn{2}{c}{\textbf{Overall}} \tabularnewline
\cmidrule(lr){3-17} \cmidrule(lr){18-21} \cmidrule(lr){22-23}
& & \multicolumn{8}{c}{\textbf{Categories}} & \multicolumn{5}{c}{\textbf{Difficulty}} & & & \multicolumn{2}{c}{\textbf{Level}} & & & & \tabularnewline
\cmidrule(lr){3-10} \cmidrule(lr){11-15} \cmidrule(lr){18-19}
\textbf{Model} & \textbf{Config} & Describe & Mention & Length limit & Linguistics & Grammar & Textual & Math & Perspective & B & I & A & C & Cr & \textbf{Avg} & \ensuremath{\Delta} & C & P & \textbf{Avg} & \ensuremath{\Delta} & \textbf{Avg} & \ensuremath{\Delta} \tabularnewline
\midrule
 & Baseline & 60.38 & 36.13 & 28.34 & 35.01 & 41.11 & 48.72 & 30.28 & 26.67 & 49.77 & 42.12 & 44.80 & 39.51 & \textbf{40.48} & 42.76 & & 28.87 & 11.00 & 24.40 & & 33.58 &  \tabularnewline
\rowcolor{blond!65}\cellcolor{white}\multirow{-2}{*}{LaViDa~\cite{li2025lavida} } & \textbf{Ours} & \textbf{66.35} & \textbf{40.41} & \textbf{28.52} & \textbf{36.83} & \textbf{41.42} & \textbf{56.41} & \textbf{38.06} & \textbf{32.50} & \textbf{60.45} & \textbf{46.59} & \textbf{49.11} & \textbf{46.39} & 36.43 & \textbf{47.38} & \inc{4.6} & \textbf{31.65} & \textbf{13.00} & \textbf{26.99} & \inc{2.6} & \textbf{37.18} & \inc{3.6} \tabularnewline
\midrule
 & Baseline & 34.56 & 31.22 & 12.19 & 15.41 & 17.11 & \textbf{32.02} & \textbf{42.50} & 20.83 & 30.68 & 24.65 & 20.22 & 27.10 & \textbf{32.33} & 25.99 & & 20.26 & \textbf{8.00} & 17.20 & & 21.59 &  \tabularnewline
\rowcolor{blond!65}\cellcolor{white}\multirow{-2}{*}{\makecell[l]{LaViDa-\\Reason~\cite{li2025lavida}}} & \textbf{Ours} & \textbf{38.11} & \textbf{34.18} & \textbf{20.12} & \textbf{21.18} & \textbf{24.26} & 26.97 & 40.00 & \textbf{21.67} & \textbf{39.97} & \textbf{27.85} & \textbf{21.96} & \textbf{29.83} & 31.16 & \textbf{29.13} & \inc{3.1} & \textbf{23.38} & 4.00 & \textbf{18.53} & \inc{1.3} & \textbf{23.83} & \inc{2.2} \tabularnewline
\midrule
 & Baseline & 74.57 & 46.75 & 6.52 & 43.48 & 31.25 & 58.87 & 53.23 & 30.83 & \textbf{53.56} & 43.53 & 51.99 & 46.12 & 49.29 & 46.86 & & 36.15 & 17.17 & 31.43 & & 39.15 &  \tabularnewline
\rowcolor{blond!65}\cellcolor{white}\multirow{-2}{*}{LLaDA-V~\cite{you2026lladav}} & \textbf{Ours} & \textbf{75.93} & \textbf{59.97} & \textbf{12.55} & \textbf{54.38} & \textbf{43.58} & \textbf{68.27} & \textbf{59.14} & \textbf{46.67} & 52.89 & \textbf{50.32} & \textbf{63.84} & \textbf{49.13} & \textbf{50.24} & \textbf{52.28} & \inc{5.4} & \textbf{39.68} & \textbf{23.23} & \textbf{35.59} & \inc{4.2} & \textbf{43.94} & \inc{4.8} \tabularnewline
\midrule
 & Baseline & 50.41 & 37.28 & 31.73 & 23.05 & 33.67 & 24.55 & \textbf{26.34} & 16.67 & \textbf{50.23} & 33.55 & 37.92 & 33.88 & 27.56 & 35.39 & & 24.74 & \textbf{4.00} & 19.53 & & 27.46 &  \tabularnewline
\rowcolor{blond!65}\cellcolor{white}\multirow{-2}{*}{\makecell[l]{MMaDA-\\MixCoT~\cite{yang2025mmada}}} & \textbf{Ours} & \textbf{58.35} & \textbf{38.88} & \textbf{33.14} & \textbf{25.30} & \textbf{33.84} & \textbf{32.55} & 20.24 & \textbf{37.50} & 47.27 & \textbf{39.23} & \textbf{38.87} & \textbf{38.09} & \textbf{39.56} & \textbf{39.94} & \inc{4.5} & \textbf{26.37} & \textbf{4.00} & \textbf{20.75} & \inc{1.2} & \textbf{30.34} & \inc{2.9} \tabularnewline
\midrule
 & Baseline & 73.20 & 55.62 & 42.80 & 48.97 & 51.39 & 46.82 & 40.05 & \textbf{43.52} & 67.33 & 48.06 & \textbf{62.12} & 49.11 & 58.67 & 53.53 & & 33.19 & 19.00 & 29.62 & & 41.58 &  \tabularnewline
\rowcolor{blond!65}\cellcolor{white}\multirow{-2}{*}{LaViDa-O~\cite{li2026lavidao}} & \textbf{Ours} & \textbf{75.74} & \textbf{56.91} & \textbf{45.83} & \textbf{62.56} & \textbf{56.99} & \textbf{62.50} & \textbf{42.20} & 37.96 & \textbf{68.25} & \textbf{57.01} & 58.34 & \textbf{57.74} & \textbf{62.44} & \textbf{59.22} & \inc{5.7} & \textbf{36.24} & \textbf{21.00} & \textbf{32.41} & \inc{2.8} & \textbf{45.82} & \inc{4.2} \tabularnewline
\bottomrule
\end{tabular}}
\vspace{-0.4cm}
\end{table*}

\tit{Extended Comparison with Competitors}
Table~\ref{tab:competitors} reports a per-benchmark breakdown of the comparison with training-free decoding methods, showing how their effectiveness varies across backbones and decoding rates. Across both backbones and all three decoding rates, \ours improves over the baseline on every benchmark ($30$ out of $30$ cases), outperforming the full residual. The benefits of state-conditioned temporal correction are therefore not driven by isolated benchmarks.
The comparison with existing methods reveals a different pattern across backbones. On LaViDa, MPD-PAC leads on all five benchmarks at $K=1$, with \ours ranking second throughout. Under parallel decoding, however, \ours achieves the highest average accuracy at both $K=2$ and $K=4$, with large gains on MathVista at $K=4$ (from $10.8$ to $19.3$). On MMaDA-MixCoT, \ours achieves the highest average at every decoding rate, leading on four benchmarks at $K=1$ and $K=2$, and on three at $K=4$. At $K=2$, it ties PSP+VRG on MathVista. Unlike MPD-PAC and PSP+VRG, whose effectiveness varies substantially across backbones, \ours improves every benchmark under all three decoding rates.
\begin{table}[t]
\centering
\caption{Inference latency and additional GPU memory used by \ours on 100 ScienceQA validation examples. Memory percentages are relative to baseline peak GPU memory.}
\label{tab:computational_cost}
\setlength{\tabcolsep}{.2em}
\resizebox{\columnwidth}{!}{%
\begin{tabular}{lccccccc}
\toprule
& & \multicolumn{4}{c}{\textbf{Latency}}
& \multicolumn{2}{c}{\textbf{GPU memory}} \\
\cmidrule(lr){3-6}\cmidrule(lr){7-8}
\textbf{Model} & \textbf{Block}
& \textbf{Base (s)} & \textbf{Ours (s)}
& \textbf{Overhead} & \textbf{ms/step}
& \textbf{$\Delta$ Mem.} & \textbf{Overhead} \\
\midrule
LaViDa~\cite{li2025lavida}         & 64  & 9.77  & 10.64 & +8.9\% & 3.41 & +164MiB & +0.95\% \\
LaViDa-Reason~\cite{li2025lavida}  & 128 & 9.76  & 10.62 & +8.8\% & 3.35 & +164MiB & +0.95\% \\
LLaDA-V~\cite{you2026lladav}       & 128 & 57.13 & 58.16 & +1.8\% & 4.00 & +164MiB & +0.78\% \\
MMaDA-MixCoT~\cite{yang2025mmada}  & 64  & 34.77 & 35.65 & +2.5\% & 3.42 & +164MiB & +0.80\% \\
LaViDa-O~\cite{li2026lavidao}      & 32  & 21.91 & 23.50 & +7.3\% & 6.22 & +164MiB & +0.74\% \\
\bottomrule
\end{tabular}}
\vspace{-0.4cm}
\end{table}

\begin{table*}[t]
\centering
\caption{Reasoning accuracy by benchmark with $K \in \{1,2,4\}$
tokens decoded per step (256 tokens, block size 64).
$\Delta$ is the change in average accuracy from each model's
baseline under the same decoding configuration.
Best scores are bold and second-best scores are underlined
within each configuration.
\textsuperscript{\dag} marks the additional image-free forward
pass used by PSP+VRG at each step.}
\label{tab:competitors}
\vspace{-0.2cm}
\setlength{\tabcolsep}{.5em}
\resizebox{\textwidth}{!}{
\begin{tabular}{l *{14}{c}}
\toprule
& \multicolumn{7}{c}{\textbf{LaViDa~\cite{li2025lavida}}}
& \multicolumn{7}{c}{\textbf{MMaDA-MixCoT~\cite{yang2025mmada}}}
\tabularnewline
\cmidrule(lr){2-8} \cmidrule(lr){9-15}
\textbf{Method}
& \makecell{Math\\Vision}
& \makecell{SQA\\EA}
& \makecell{SQA\\LEA}
& \makecell{Math\\Verse}
& \makecell{Math\\Vista}
& \textbf{Avg} & $\Delta$
& \makecell{Math\\Vision}
& \makecell{SQA\\EA}
& \makecell{SQA\\LEA}
& \makecell{Math\\Verse}
& \makecell{Math\\Vista}
& \textbf{Avg} & $\Delta$
\tabularnewline
\midrule

\rowcolor{gray!15}
\multicolumn{15}{l}{\textbf{$K=1$}}
\tabularnewline
Baseline
& 9.11 & 59.69 & 52.50 & 17.46 & 24.80 & 32.71 &
& 10.36 & 47.79 & 46.50 & 15.69 & 27.20 & 29.51 &
\tabularnewline
MPD-PAC
& \textbf{10.95} & \textbf{65.84} & \textbf{62.47}
& \textbf{19.92} & \textbf{33.20} & \textbf{38.48} & \inc{5.8}
& 10.16 & 46.46 & 48.14 & 16.35 & 27.00 & 29.62 & \inc{0.1}
\tabularnewline
PSP
& 9.41 & 60.88 & 53.30 & 18.53 & 26.70 & 33.76 & \inc{1.0}
& 10.10 & 46.75 & 46.26 & 16.22 & 28.10 & 29.49 & \deczero
\tabularnewline
PSP+VRG\textsuperscript{\dag}
& 9.14 & 31.88 & 18.79 & 17.59 & 26.90 & 20.86 & \dec{11.9}
& 8.98 & 47.84 & 48.19 & 15.81 & \textbf{32.90}
& 30.75 & \inc{1.2}
\tabularnewline
ST-Veto
& 8.91 & 59.35 & 51.81 & 17.26 & 25.70 & 32.61 & \dec{0.1}
& 10.26 & 47.45 & 46.36 & 15.61 & 28.40 & 29.61 & \inc{0.1}
\tabularnewline
\midrule
Full Residual
& 10.07 & 64.35 & 57.36 & 19.26 & 28.70 & 35.95 & \inc{3.2}
& \underline{11.48} & \underline{51.17} & \underline{50.37}
& \underline{19.01} & 31.00 & \underline{32.61} & \inc{3.1}
\tabularnewline
\rowcolor{blond!65}
\textbf{Ours}
& \underline{10.86} & \underline{64.60} & \underline{60.04}
& \underline{19.54} & \underline{32.30} & \underline{37.47}
& \inc{4.8}
& \textbf{12.76} & \textbf{52.31} & \textbf{52.55}
& \textbf{21.73} & \underline{31.10} & \textbf{34.09}
& \inc{4.6}
\tabularnewline
\midrule

\rowcolor{gray!15}
\multicolumn{15}{l}{\textbf{$K=2$}}
\tabularnewline
Baseline
& 6.48 & 56.27 & 43.08 & 12.77 & 19.70 & 27.66 &
& 9.80 & 47.25 & 44.27 & 16.09 & 28.20 & 29.12 &
\tabularnewline
MPD-PAC
& \underline{9.14} & \underline{60.88} & \textbf{53.05}
& \textbf{18.50} & \underline{29.40} & \underline{34.20}
& \inc{6.5}
& 9.34 & 44.08 & 44.97 & 14.75 & \underline{29.80}
& 28.59 & \dec{0.5}
\tabularnewline
PSP
& 6.64 & 55.88 & 43.48 & 13.07 & 20.00 & 27.81 & \inc{0.2}
& 9.87 & 45.02 & 43.78 & 16.40 & 27.90 & 28.59 & \dec{0.5}
\tabularnewline
PSP+VRG\textsuperscript{\dag}
& 6.51 & 20.87 & 11.65 & 13.68 & 22.30 & 15.00 & \dec{12.7}
& 9.41 & 45.56 & 47.84 & 15.79 & \textbf{30.80}
& 29.88 & \inc{0.8}
\tabularnewline
ST-Veto
& 6.25 & 56.52 & 43.53 & 12.13 & 18.90 & 27.47 & \dec{0.2}
& 9.21 & 46.80 & 44.87 & 16.47 & 26.70 & 28.81 & \dec{0.3}
\tabularnewline
\midrule
Full Residual
& 6.94 & 59.64 & 48.49 & 13.48 & 24.20 & 30.55 & \inc{2.9}
& \underline{10.72} & \underline{48.93} & \underline{48.44}
& \underline{18.88} & 28.20 & \underline{31.04} & \inc{1.9}
\tabularnewline
\rowcolor{blond!65}
\textbf{Ours}
& \textbf{9.18} & \textbf{62.87} & \underline{52.95}
& \underline{16.85} & \textbf{29.60} & \textbf{34.29}
& \inc{6.6}
& \textbf{12.40} & \textbf{51.61} & \textbf{51.91}
& \textbf{20.28} & \textbf{30.80} & \textbf{33.40}
& \inc{4.3}
\tabularnewline
\midrule

\rowcolor{gray!15}
\multicolumn{15}{l}{\textbf{$K=4$}}
\tabularnewline
Baseline
& 2.04 & 47.55 & 38.97 & 3.25 & 10.80 & 20.52 &
& 7.83 & 38.08 & 37.58 & 14.04 & 22.10 & 23.92 &
\tabularnewline
MPD-PAC
& \textbf{4.51} & 48.74 & 40.01 & \textbf{9.39}
& \underline{17.90} & \underline{24.11} & \inc{3.6}
& 7.47 & 35.89 & 36.84 & 13.02 & 23.10 & 23.26 & \dec{0.7}
\tabularnewline
PSP
& 2.27 & 47.25 & 39.07 & 3.48 & 11.60 & 20.73 & \inc{0.2}
& 8.39 & 38.08 & 37.18 & 14.44 & 23.70 & 24.36 & \inc{0.4}
\tabularnewline
PSP+VRG\textsuperscript{\dag}
& 2.20 & 22.81 & 9.37 & 4.64 & 12.30 & 10.26 & \dec{10.3}
& 8.55 & 41.70 & \textbf{41.84} & 14.37 & \textbf{28.60}
& \underline{27.01} & \inc{3.1}
\tabularnewline
ST-Veto
& 1.61 & 47.69 & 39.91 & 3.40 & 11.20 & 20.76 & \inc{0.2}
& 7.83 & 38.87 & 38.32 & 14.21 & 23.90 & 24.63 & \inc{0.7}
\tabularnewline
\midrule
Full Residual
& 2.14 & \underline{50.92} & \underline{44.32}
& 3.83 & 12.80 & 22.80 & \inc{2.3}
& \underline{9.74} & \underline{42.34} & 39.37
& \underline{15.25} & 26.20 & 26.58 & \inc{2.7}
\tabularnewline
\rowcolor{blond!65}
\textbf{Ours}
& \underline{3.91} & \textbf{52.55} & \textbf{45.71}
& \underline{7.18} & \textbf{19.30} & \textbf{25.73}
& \inc{5.2}
& \textbf{9.80} & \textbf{43.38} & \underline{41.40}
& \textbf{16.83} & \underline{26.90} & \textbf{27.66}
& \inc{3.7}
\tabularnewline
\bottomrule
\end{tabular}
}
\vspace{-0.2cm}
\end{table*}

\tit{Additional Analysis on Computational Cost}
These improvements come at little additional computational cost. To quantify this overhead, we measure the inference latency and GPU memory consumption of \ours across the five understanding models. Table~\ref{tab:computational_cost} reports the results. All measurements are performed on a single NVIDIA A100-SXM-64GB GPU using BF16 inference, a batch size of $1$, and $256$ denoising steps with one token decoded per step. We evaluate $100$ ScienceQA validation samples, running the baseline and \ours consecutively on the same GPU in randomized order to ensure a controlled comparison. Inference latency is measured as the median generation time per sample, excluding model loading and evaluation. As shown in the table, \ours introduces a latency overhead ranging from $1.8\%$ to $8.9\%$, corresponding to $3.4$--$4.0$\,ms per denoising step on four of the five models. LaViDa-O exhibits a higher absolute overhead of $6.2$\,ms per step. Since the additional computation is approximately constant across the other models, its relative impact is greater on faster architectures, reaching $8.9\%$ on LaViDa and $8.8\%$ on LaViDa-Reason. In terms of memory, \ours requires an additional $164$\,MiB across all models, comprising $100$\,MiB for the state clocks stored in FP32 and $64$\,MiB for the previous-step attention outputs stored in BF16. This corresponds to less than $1\%$ of the baseline peak GPU memory in every case. Overall, these results show that \ours introduces a modest computational overhead and a negligible memory footprint, without requiring additional forward passes or modifications to the model architecture.

\section{Qualitative Results}
\label{app:qualitative}

\begin{figure*}[t]
\centering
\includegraphics[width=\textwidth]{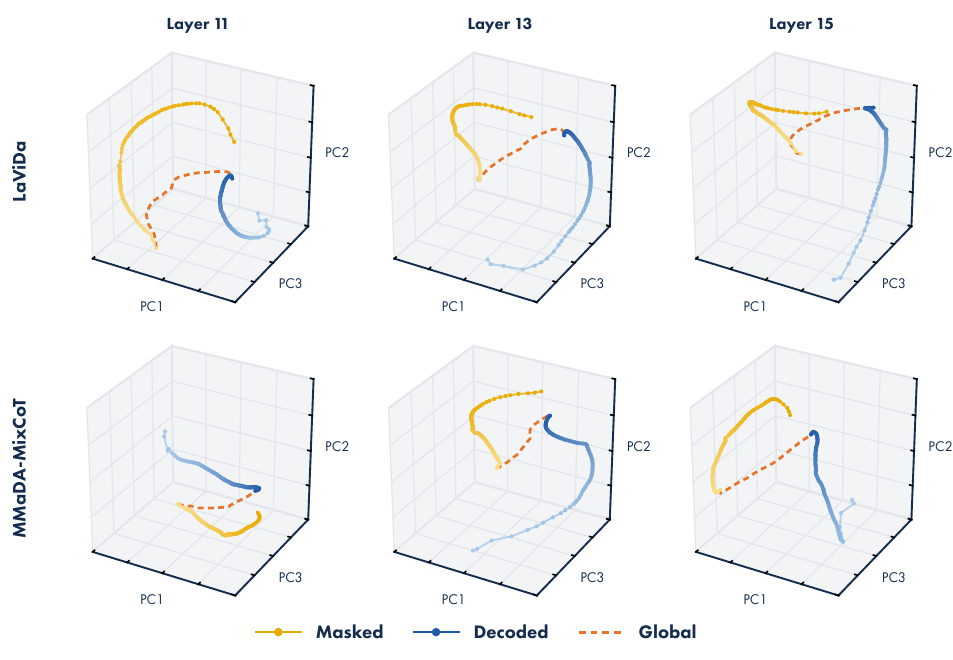}
\vspace{-0.0cm}
\caption{\textbf{State-conditioned clock trajectories.}
Visualization of the masked, decoded, and global clocks projected onto the first three principal components at layers 11, 13, and 15 of LaViDa (top) and MMaDA-MixCoT (bottom). Each trajectory follows the evolution of the corresponding clock throughout denoising.}
\label{fig:clock_qual}
\vspace{0.4cm}
\end{figure*}

\tit{Qualitative Analysis of State Clocks}
Figure~\ref{fig:clock_qual} provides a qualitative visualization of the temporal trajectories of masked and decoded tokens across different layers of LaViDa and MMaDA-MixCoT. The distinction between the two temporal dynamics is clearly visible across both architectures and all visualized layers. Notably, masked and decoded clocks differ not merely by a constant offset, but exhibit substantially different trajectory shapes and evolution patterns throughout denoising. The global clock blends these distinct dynamics, failing to faithfully represent either token state. These qualitative observations corroborate our quantitative findings and further motivate the need for state-conditioned temporal correction.

\begin{figure*}[t]
\centering
\includegraphics[width=\textwidth]{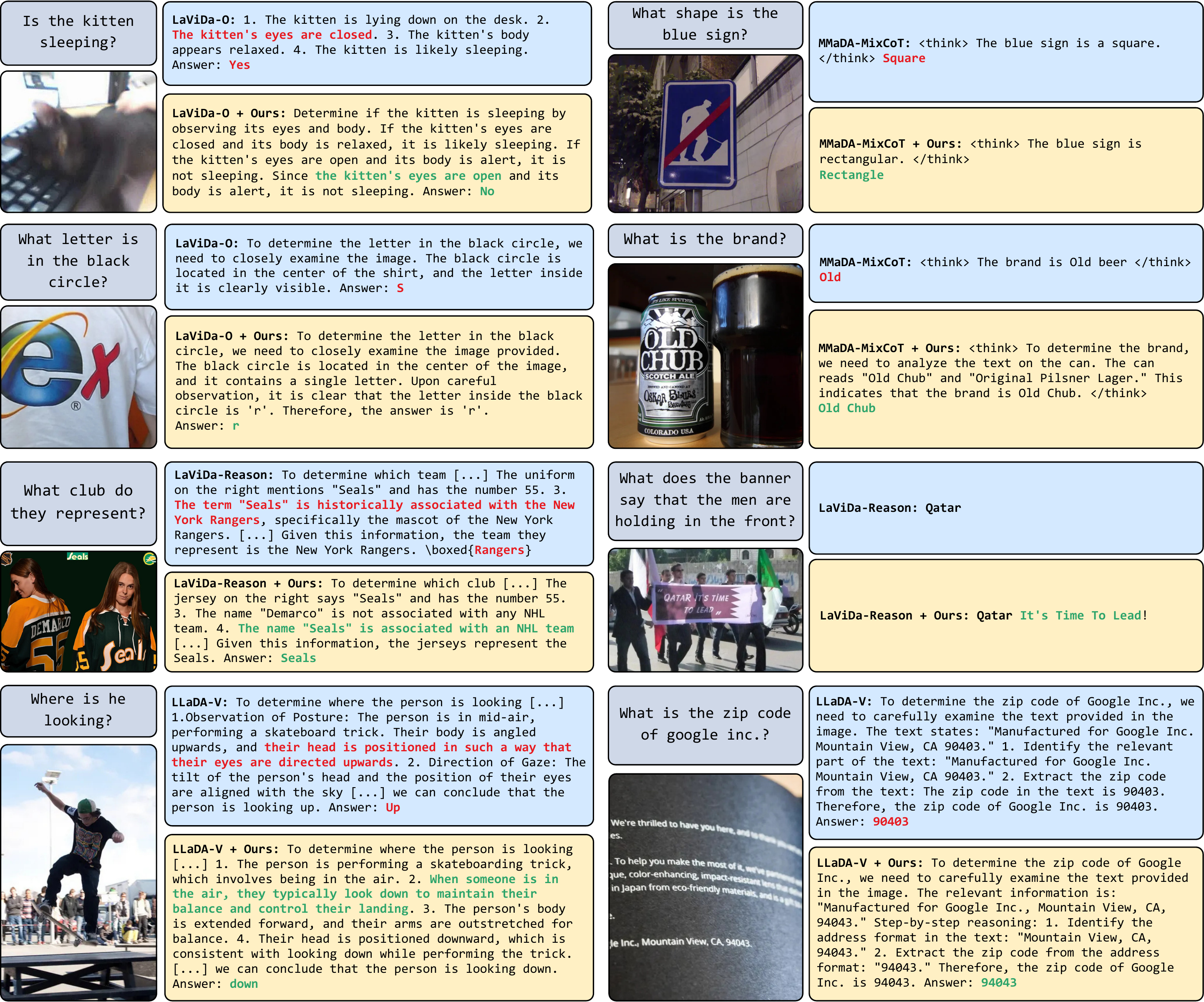}
\vspace{-0.0cm}
\caption{\textbf{Qualitative visual question answering results.}
Baseline responses (blue) are compared with Denoising Residuals (yellow) across different multimodal diffusion language models. Our method recovers visual details missed or misinterpreted by the baseline, including object attributes, text in images, and fine-grained visual information.}
\label{fig:qual_vqa}
\vspace{-0.0cm}
\end{figure*}

\begin{figure*}[t]
\centering
\includegraphics[width=\textwidth]{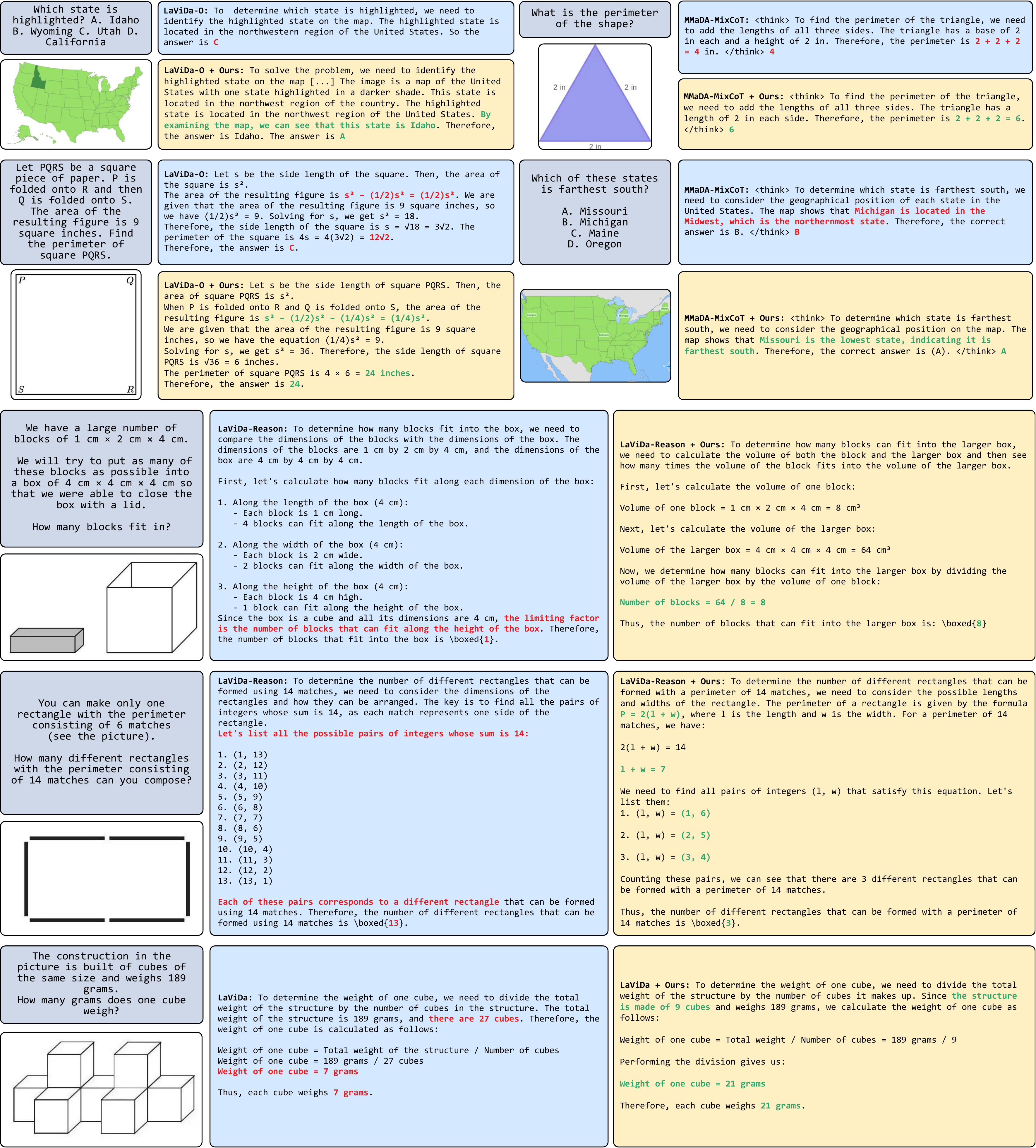}
\vspace{-0.0cm}
\caption{\textbf{Qualitative examples of visual and mathematical reasoning.}
Comparison between baseline (blue) and Denoising Residuals (yellow) on questions involving spatial understanding, counting, geometry, and arithmetic reasoning. Activation reuse helps correct errors in visual interpretation and intermediate reasoning steps, leading to more accurate final answers.}
\label{fig:qual_reasoning}
\vspace{-0.0cm}
\end{figure*}

\begin{figure*}[t]
\centering
\includegraphics[width=\textwidth]{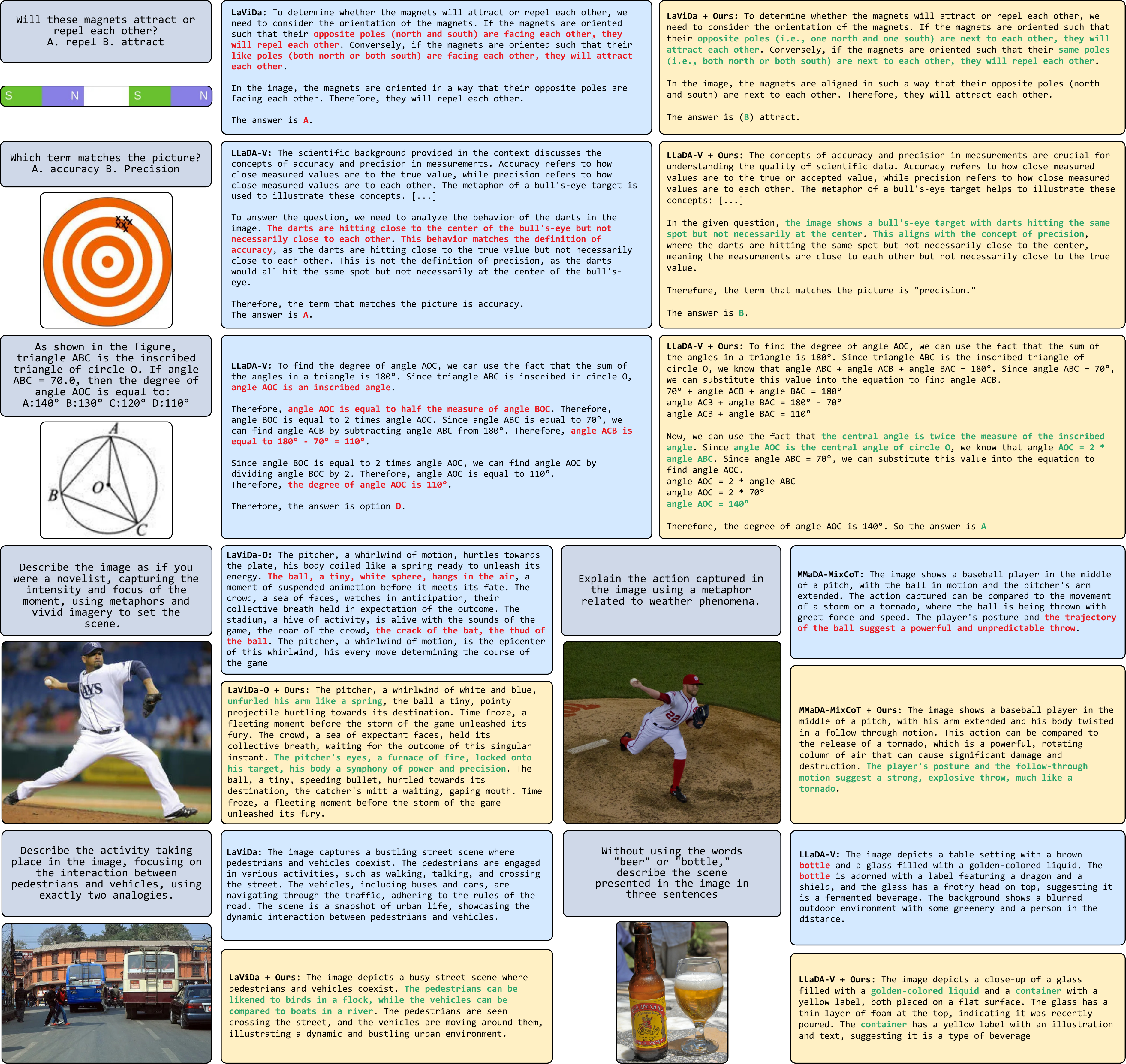}
\vspace{-0.0cm}
\caption{\textbf{Qualitative examples of scientific reasoning and instruction following.}
Comparison between baseline (blue) and Denoising Residuals (yellow) on reasoning questions (top) and image-grounded instructions (bottom). Our method improves reasoning accuracy and better follows the stylistic and lexical constraints in the prompts.}
\label{fig:qual_if}
\vspace{-0.0cm}
\end{figure*}

\begin{figure*}[t]
\centering
\includegraphics[
    width=\textwidth,
    height=0.8\textheight,
    keepaspectratio
]{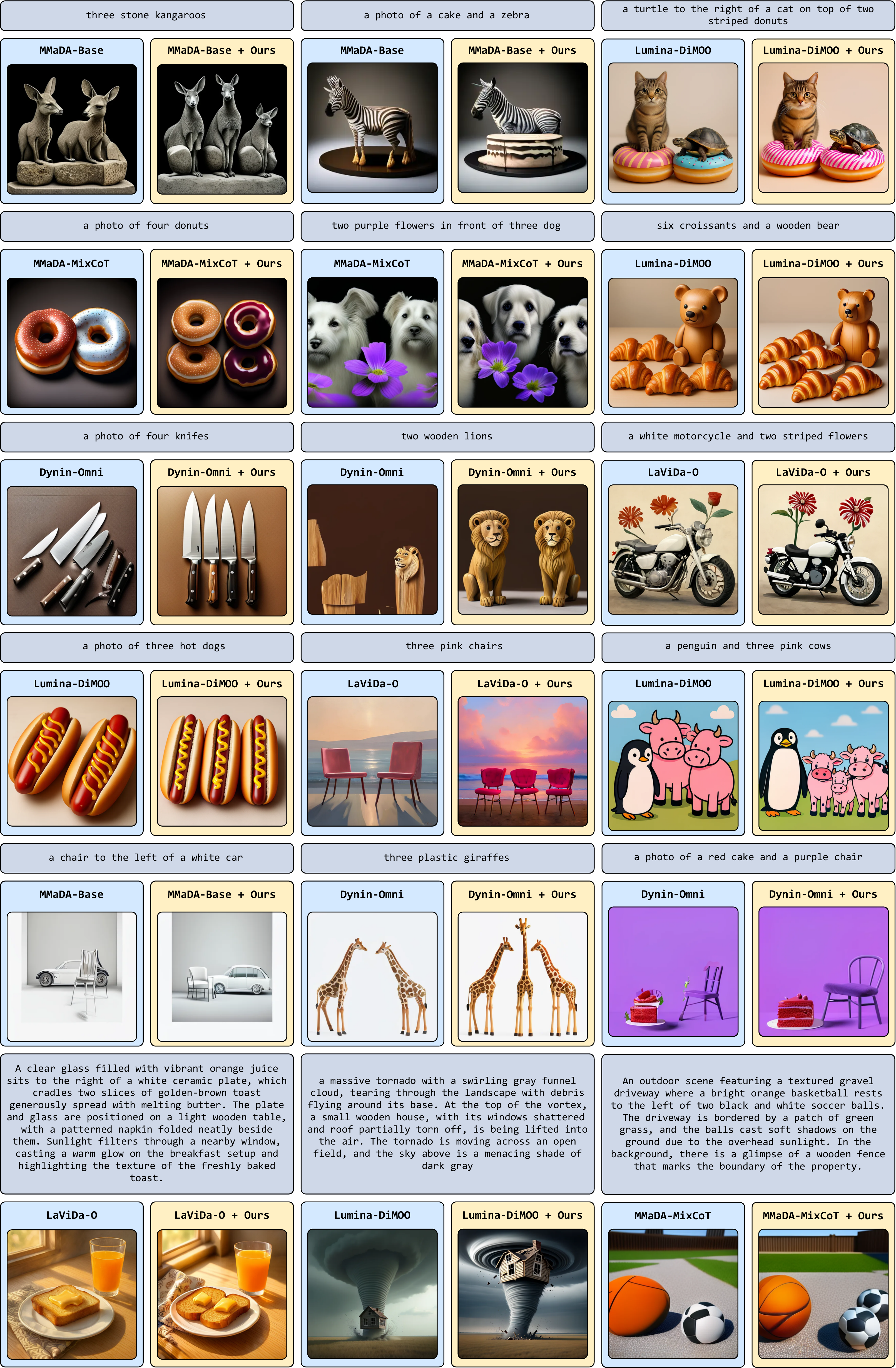}\vspace{-0.0cm}
\caption{\textbf{Qualitative text-to-image generation results across five backbones.}
Images generated with standard decoding (blue) and Denoising Residuals (yellow) from identical text prompts. The examples illustrate improvements in object counting, spatial relationships, and compositional fidelity, including multi-object scenes and complex descriptions.}
\label{fig:qual_generation}
\vspace{-0.0cm}
\end{figure*}

\tit{Qualitative Examples}
Figures~\ref{fig:qual_vqa}--\ref{fig:qual_generation} present qualitative comparisons between standard decoding and Denoising Residuals across visual question answering, reasoning, instruction following, and image generation.

\tinytit{Visual Question Answering}
As shown in Fig.~\ref{fig:qual_vqa}, Denoising Residuals helps recover fine-grained visual information that the baseline overlooks or misinterprets. For instance, the method identifies the complete brand name ``Old Chub'' rather than ``Old'', recovers the full text of a banner, and correctly extracts a postal code from an image. These examples suggest that reusing intermediate activations can improve the preservation of visual evidence throughout denoising.

\tinytit{Visual and Mathematical Reasoning}
Figure~\ref{fig:qual_reasoning} illustrates improvements that extend beyond visual recognition to multi-step reasoning. Denoising Residuals corrects errors in geometric calculations, object counting, and spatial interpretation. For example, it correctly determines that eight blocks fit inside a larger cube, whereas the baseline predicts only one, and identifies three possible rectangles with a perimeter of 14 matches, compared with the baseline's thirteen. Figure~\ref{fig:qual_if} further illustrates improvements in scientific reasoning, including magnetic interactions and geometric relationships.

\tinytit{Instruction Following}
The bottom examples of Fig.~\ref{fig:qual_if} show how Denoising Residuals can better satisfy constraints imposed on image-grounded responses. In particular, the method incorporates the two requested analogies when describing a street scene and avoids prohibited words when describing a beverage. These examples complement the quantitative improvements on instruction-following benchmarks.

\tinytit{Image Generation}
Figure~\ref{fig:qual_generation} extends the comparison to five image-generation backbones. Denoising Residuals often improves adherence to object counts, as illustrated by prompts requesting four donuts, three hot dogs, or three chairs. Other examples show improved compositional alignment, including the relative placement of a chair and a car, and a house lifted by a tornado. These results illustrate that activation reuse can also benefit visual synthesis, particularly for prompts requiring multiple objects or specific spatial relationships.

\begin{figure*}[t]
\centering
\includegraphics[width=\textwidth]{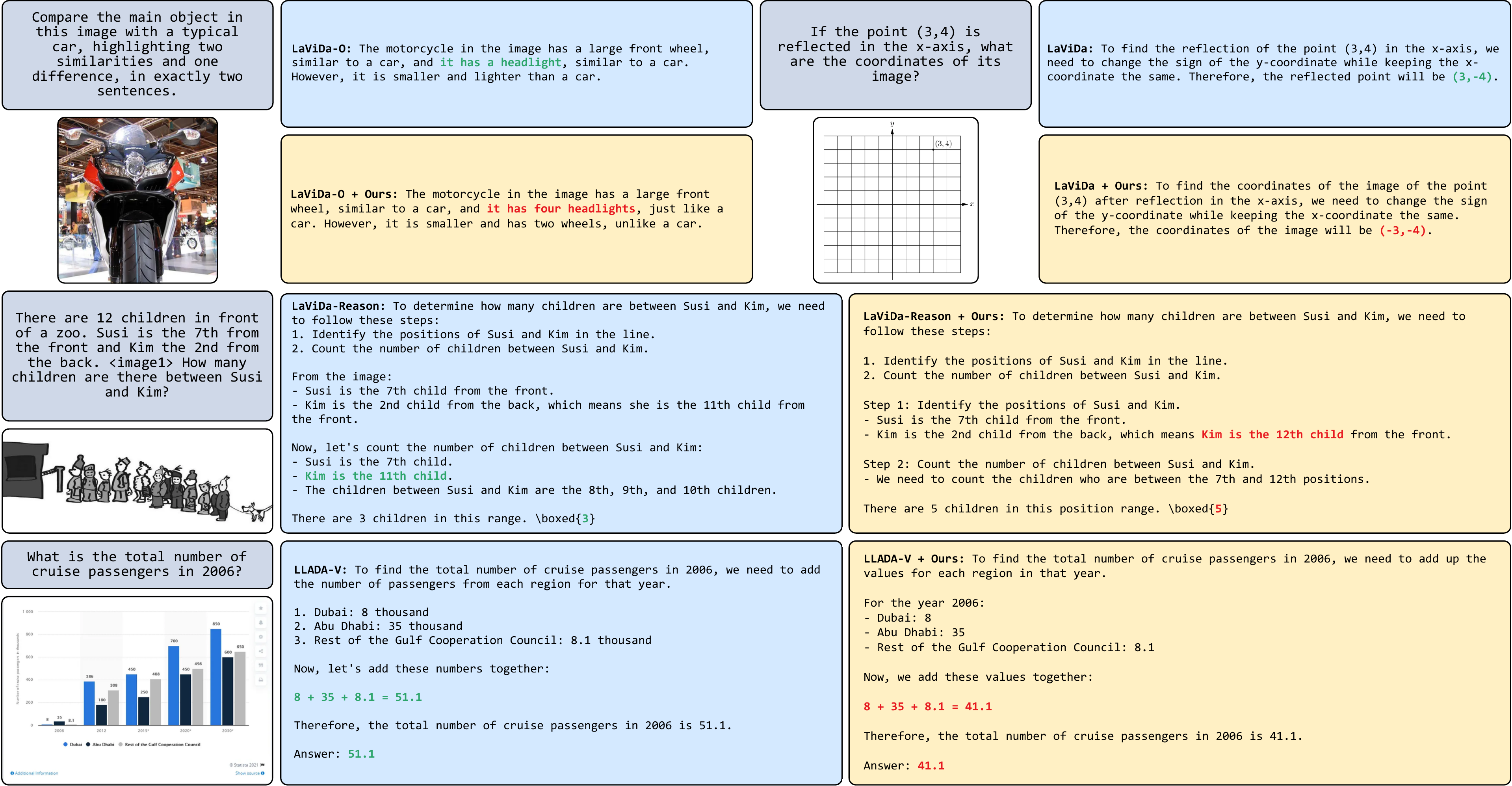}
\vspace{-0.0cm}
\caption{\textbf{Qualitative failure cases of Denoising Residuals.}
Examples where activation reuse introduces errors absent from the baseline. These include hallucinated visual attributes (LaViDa-O), incorrect coordinate transformations (LaViDa), counting errors (LaViDa-Reason), and arithmetic mistakes despite correctly extracted chart values (LLaDA-V). Baseline responses are shown in blue and Denoising Residuals in yellow.}
\label{fig:qual_failure}
\vspace{-0.0cm}
\end{figure*}

\tit{Failure Cases}
Despite its overall improvements, Denoising Residuals can occasionally introduce errors in otherwise correct predictions. Figure~\ref{fig:qual_failure} illustrates four representative cases spanning visual understanding and mathematical reasoning.
In visual understanding, LaViDa-O satisfies the requested two-sentence constraint but incorrectly attributes four headlights to a motorcycle. In mathematical reasoning, LaViDa changes a correct reflection result from $(3,-4)$ to $(-3,-4)$, while LaViDa-Reason misidentifies a child's position in a queue, leading to an incorrect count. Similarly, LLaDA-V correctly extracts the numerical values from a chart but produces an incorrect sum.

These examples show that preserving past activations does not guarantee their correctness. While activation reuse can retain useful information across denoising steps, it may propagate or reinforce inaccurate intermediate representations, occasionally degrading otherwise correct predictions.

\section{Limitations}
Despite its effectiveness, Denoising Residuals has some limitations. 
First, although our method requires no training, the state clocks must be calibrated for each backbone using a small set of representative samples. Whether these clocks can be transferred across architectures remains unexplored. 
Second, the improvements are not uniform across models and tasks. While reasoning and instruction following consistently benefit from activation reuse, gains on general VQA are less pronounced, and image generation shows mixed results, with a small average decrease on LaViDa-O. This suggests that the usefulness of past activations depends on the underlying architecture and the task. 
Finally, carrying attention outputs across steps introduces additional inference latency and memory consumption. Although these costs remain limited in our experiments, they may become relevant in resource-constrained settings. Future work could investigate more efficient implementations, transferable state clocks, and adaptive mechanisms for controlling how much past information is retained.

\end{document}